%% file: main.tex
\pdfoutput=1
\documentclass{article}
\usepackage{microtype}
\usepackage{graphicx}
\usepackage{booktabs}
\usepackage{hyperref}

\usepackage[preprint]{icml2027}
\usepackage{amsmath}
\usepackage{amssymb}
\usepackage{amsthm}
\usepackage{xcolor}
\usepackage{multirow}
\usepackage[capitalize,noabbrev]{cleveref}
\usepackage{algorithm}
\usepackage{algorithmic}
\theoremstyle{plain}
\newtheorem*{propone}{Proposition 1}
\newtheorem*{lemthree}{Lemma 3}
\newtheorem*{propfive}{Proposition 5}
\newcommand{\fstar}{f^{\ast}}

\icmltitlerunning{One Label to Identify, Not to Supervise}

\begin{document}

\twocolumn[
  \icmltitle{One Label to Identify, Not to Supervise:\\
    Escaping Majority Lock-in in Label-Free Self-Improvement}
  \begin{icmlauthorlist}
    \icmlauthor{Paul-Peter Arslan}{ind}
  \end{icmlauthorlist}
  \icmlaffiliation{ind}{Independent researcher}
  \icmlcorrespondingauthor{Paul-Peter Arslan}{paulpeterarslan@gmail.com}
  \icmlkeywords{label-free reinforcement learning, self-improvement, majority vote, systematic errors}
  \vskip 0.3in
]
\printAffiliationsAndNotice{}

\begin{abstract}
Label-free self-improvement rewards a language model for agreeing with itself. This breaks down on systematic
errors: when the model counts both ends of every date interval, its majority answer is the error, and the reward
reinforces it. We show that no reward computed from the model alone can correct such errors in general, and that a
label can, if it is spent to identify rather than to supervise. Diagnose-Then-Repair (DTR) uses a label to identify
which candidate procedure is correct, including procedures the model writes itself, and then rewards every problem
with that procedure's answer: once identification succeeds, the reward is the ground truth on every problem, obtained
from one label instead of one label per problem. In a pre-registered study on 14 model-task cells whose wrong majority a nameable
procedure explains, the vote stayed wrong on all 14 and DTR escaped on all 14, above 0.97 accuracy. The same label
used as supervision, with or without the vote, did not; a vote shifted by the offset the label reveals matched DTR
when the error was a constant shift, but not when it depended on the problem. With procedures written by the model,
DTR escaped on 6 of 7 cells whose errors other authors had reported, while pure RLVR on exactly the problems DTR
labelled escaped on none. Without any label, it also outperformed CoVerRL,
a method designed against this trap.
\end{abstract}

\section{Introduction}

\begin{figure*}[t]
  \centering
  \includegraphics[width=\linewidth]{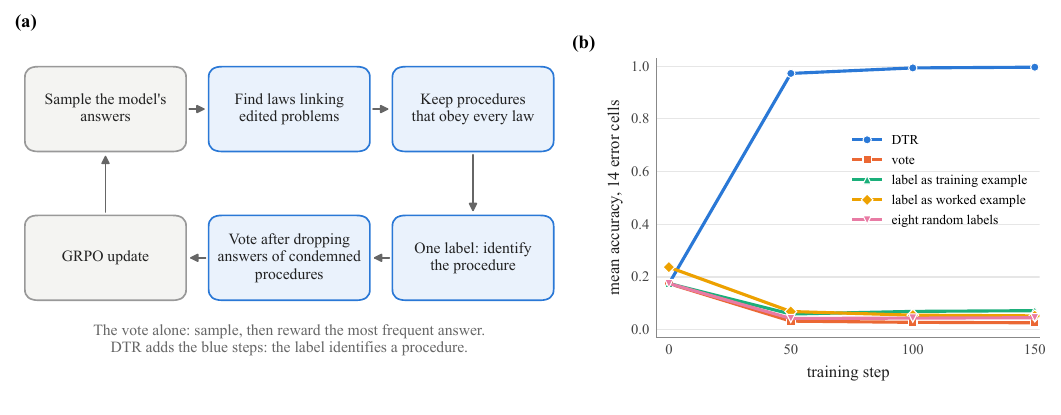}
  \vspace{-1.5em}
  \caption{\textbf{One label identifies the procedure, and the model leaves its error.} (a) DTR inside a label-free
  training loop. The diagnosis (blue) runs at steps 1, 51 and 101. (b) Mean accuracy over the 14 error cells of the
  pre-registered study (three runs per cell). Every other use of the same label falls with the vote; DTR rises within
  50 steps. The label as worked example starts higher because its prompt contains the solved problem.}
  \label{fig:overview}
  \vspace{-0.5em}
\end{figure*}

Ask a language model how many days there are from March 3 to March 10. A model that counts both ends answers 8
instead of 7, and it does so on every interval, so 8 is also its majority answer. Label-free self-improvement rewards
that majority \citep{zuo2025}, the model's confidence \citep{zhao2025a} or its own verification \citep{pan2026}. On
this question every one of these signals rewards the error. Such systematic errors are documented on family puzzles
\citep{nezhurina2024}, date arithmetic \citep{fatemi2024} and letter counting \citep{fu2024}. Errors that a model repeats across samples are also the hardest to detect, and
they do not become rarer as models grow \citep{tan2025}. In our screen of 12 open
models on 13 task families, 21 of the 156 model-task cells had a wrong majority that a nameable wrong procedure explains, while
the correct answer was still sampled.

\textbf{The vote fails exactly here.} It is a good teacher when errors are scattered: wrong labels then point in
unrelated directions across problems and cancel in the shared update \citep{wilson2026}. A systematic error is the
opposite case, because one rule makes every label wrong in the same way. Self-improvement then sharpens what the
model already prefers \citep{huang2024}, and the correct answer can die out \citep{lin2026}. We formalise why no signal
computed from the model alone can fix this: the model is identical in a mirror world where its error is the truth
(\cref{sec:theory}).

\textbf{Our idea is to spend a label where it fixes a reward for the whole task.} A label used as a training example
supervises one problem among thousands of votes for the error. A label used to identify the procedure that the model
should follow sets a reward on every problem, because that procedure can grade any answer. DTR does this inside a
standard GRPO loop (\cref{fig:overview}a). It holds a set of candidate procedures, which the model can write itself as
programs. Laws read off the model's own answers, such as ``moving both dates one day later leaves the count
unchanged'', rule out some candidates. One label settles the rest. During training, DTR removes from the vote the
answers that only a ruled-out procedure explains.

\textbf{DTR escapes where the vote and direct supervision lock in} (\cref{fig:overview}b). In a pre-registered study,
the same label given as a training example or as a worked example left 13 of the 14 error cells below 0.10. So did
eight random labels, while DTR took all 14 above 0.97. Training on the labelled problem alone, with no vote at all,
stayed below 0.90 on the three core cells. When the model wrote the candidate procedures, DTR escaped on 12 of
the 14 cells. Without any label, DTR also beat CoVerRL, a method designed against this trap, on shortest-path
problems. Two follow-up studies with frozen plans took errors that others had reported, and DTR escaped where the
vote and the label used as supervision did not. Given exactly the problems that DTR labelled, pure RLVR escaped in
none of 18 runs: the labels matter less than how they are spent.

\textbf{What the comparison measures.} Once DTR has identified the procedure, its reward is the ground-truth reward,
so the results measure how cheaply that identification can be made: one label, instead of a hand-written verifier or
many labels. With a label, the label carries the identification and the laws narrow the field; without one, the laws
carry it. A calibrated vote that shifts every answer by the offset the label reveals matches DTR when the error is a
constant shift. DTR keeps its lead when the error depends on the problem, as in date arithmetic and letter
counting. On our tasks a person could write a verifier in a few lines; with DTR, no one has to
(\cref{sec:limits}). We make three contributions:
\begin{enumerate}
\setlength\itemsep{0pt}
\item A formal analysis of what label-free training cannot fix: no reward computed from the model alone removes a
  systematic error in general, laws found in the model's answers expose some errors, and one label per remaining
  direction settles the rest (\cref{sec:theory}).
\item DTR, a drop-in change to GRPO that spends a label to identify a procedure rather than to supervise one problem,
  with candidates the model can write itself (\cref{sec:dtr}).
\item A pre-registered test in which DTR escapes on all 14 error cells, while the vote and the registered uses of the
  same label stay locked in on at least 13. Two follow-up studies on errors reported by others confirm the result
  (\cref{sec:results,sec:others}).
\end{enumerate}

\section{Framework}
\label{sec:theory}

\textbf{The theory tells us where a label is needed.} It says which errors a label-free reward cannot remove, which ones laws
can expose, and how many labels the rest needs. Proofs and the other results (identification by probes, Theorem 4; finding laws in the model's answers,
Proposition 6; training dynamics, Theorem 7) are in \cref{app:proofs}.

\begin{center}
\fbox{\begin{minipage}{0.96\columnwidth}\small
\textbf{Vocabulary.} A \emph{cell} is a model with a task family. A \emph{procedure} is a deterministic map from
problems to answers; $\fstar$ is the true one, and $B$ is a finite set of candidates. A \emph{law} pairs an edit $g$ of
a problem with a relation $r$ on answers, as in metamorphic testing; it is valid if $\fstar(g(x)) = r(\fstar(x))$. The
\emph{consistent set} $Z(L)$ holds the candidates that obey every law in $L$. A candidate outside it that the model
uses is \emph{condemned}. A run \emph{escapes} if its accuracy after training is at least 0.90.
\end{minipage}}
\end{center}

\textbf{No label-free reward removes every systematic error.} A method is \emph{label-free} if its input never
contains a pair $(x, \fstar(x))$.

\begin{propone}[mirror world, informal]
If a label-free method receives the same input in two worlds whose truths are $f_1$ and $f_2$, its errors in the two
worlds sum to at least the probability that $f_1$ and $f_2$ disagree.
\end{propone}

Where the two truths differ, a pseudo-label can match at most one of them. Take a reward that reads only the model: its vote,
its confidence or its own verdicts. In a mirror world whose truth is the model's wrong procedure, the model is the
same, so the reward gets the same input, and it is wrong in one of the two worlds. Rewards for agreement across paraphrases do not
help: every consistent procedure gives the same answer to a problem and to its rewording. The proposition is a
worst-case statement. It does not say that the vote fails on every error; on scattered errors it works. It says that
any label-free reward fails in one of two worlds that the model cannot tell apart, and our screen shows that models
do make the systematic errors that create such pairs.

\textbf{Laws expose some errors and not others.}

\begin{lemthree}[informal]
A map on answers that commutes with every relation of $L$ carries $\fstar$ to a procedure that obeys every law that
$\fstar$ obeys.
\end{lemthree}

A procedure that is off by a constant therefore passes every translation law, such as ``extending the end date by one
day adds one''. A law with a different relation, such as doubling the interval, can expose it. The choice of edits
decides which errors are visible.

\textbf{What the laws leave, labels must settle.}

\begin{propfive}[one label per invisible direction, informal]
If the consistent set differs from $\fstar$ along $k$ independent directions, each confined to its own region of
problems, then one label per region identifies $\fstar$, and fewer than $k$ labels cannot, adaptive or not.
\end{propfive}

This is a teaching-dimension argument \citep{goldman1995} on the procedures that the laws leave. On our tasks a single
direction is typical, so one label is enough. Label-free DTR does not escape the mirror world: it replaces the
assumption ``the truth is the majority'' with ``the truth obeys the laws visible in the model's answers''. One
consequence for training matters below. With group-centred advantages, a group that never samples the correct
answer gives it no gradient, whatever the reward (\cref{app:proofs}, Theorem 7c).

\section{Diagnose-Then-Repair}
\label{sec:dtr}

\textbf{DTR changes only which sampled answers the vote may count.} It wraps GRPO \citep{shao2024} with a vote reward.
It needs a problem generator, a few edits per task family (for dates: shift both dates; extend the end date), and a
set of candidate procedures. \Cref{alg:dtr} gives the loop.

\begin{algorithm}[t]
\caption{Diagnose-Then-Repair (one run)}
\label{alg:dtr}
\begin{algorithmic}[1]
\small
\REQUIRE model $\pi$, problem generator, edits, candidates $B$, label budget
\FOR{step $t = 1, \dots, 150$}
  \IF{$t \in \{1, 51, 101\}$}
    \STATE answer 300 problems and their edits greedily; accept an affine law if it holds on the held-out half at
      rate $\ge 0.15$ and $\ge 3\times$ its rate under random re-pairing
    \STATE fit the weights of $B$ to 8 samples on each of 200 problems
    \STATE $Z \leftarrow$ candidates obeying every law on 400 probes; condemn the others with weight $\ge 0.01$
    \STATE \textbf{while} $|Z| > 1$ and labels remain: label the probe where $Z$ disagrees most; keep the members
      that match
    \STATE \textbf{if} the label refutes all of $Z$: fall back to the plain vote
  \ENDIF
  \STATE sample 8 answers on each of 16 problems
  \STATE drop an answer if a condemned procedure explains it and no consistent one does
  \STATE reward the plurality of the remaining answers; GRPO update
\ENDFOR
\end{algorithmic}
\end{algorithm}

\textbf{The diagnosis finds laws in the model's own answers.} A law is a regularity of the model's behaviour on the
many problems where it is right, not a fact we supply. A permutation test, which pairs problems with the answers of
other problems at random, removes relations that hold only because
the answers are constant. When the laws and the label leave only the true procedure, the reward equals the
ground-truth reward whenever the correct answer is sampled.

\textbf{Two variants.} \emph{Label-free DTR} spends no label. When several procedures stay consistent, it keeps the
one that the base model follows on the simplest instances, since what a model learns on easy instances tends to carry
over to hard ones \citep{hase2024,sun2024}. \emph{DTR with model-written procedures} replaces the declared candidates
by programs that the model writes from its own reasoning traces, so that no one supplies the candidates. It spends an identification label while more than
one program stays consistent, at most three, then two more labels on random problems to verify the survivor. Most
runs therefore use three labels: one to identify and two that, in every Test of Time run, refuted nothing.

\section{Protocol}
\label{sec:protocol}

\textbf{We pre-registered the study on OSF before any confirmatory training} (\url{https://osf.io/7e8gw}), with two
dated addenda. The
registration fixes the hypotheses, the cells, the methods, the tests and the sentence reported for each outcome
(\cref{app:prereg}). \Cref{sec:results} reports confirmatory results unless a result is marked exploratory. The
pre-registered study and the two follow-up studies report every planned run. The exploratory analyses report the runs
that had finished when they were written (2 and 3 December 2026); a few later runs are not included.

\textbf{Cells.} The candidate list was closed at 156 cells: 12 open instruction-tuned models from eight families,
from 1.7B to 14B parameters, crossed with 13 task families. Before training, ground truth classified each cell from 8
samples on each of 100 problems. In an \emph{error cell}, the plurality answer is right at most 40\% of the time, a
declared wrong procedure takes at least 10\% of the samples and explains at least half of the wrong ones, and the
correct answer is still sampled at least 1\% of the time. A public randomness beacon then selected 3 core cells and
11 extension cells to test.

\textbf{Training.} Every method shares one recipe: GRPO with 8 samples at temperature 1 on 16 problems per step, LoRA
\citep{hu2022} of rank 16, learning rate $10^{-5}$, 150 steps and no KL penalty. A run trains every method of a cell
under shared seeds; there are three runs per cell for the main comparison and eight for the label-free test. The
outcome is greedy exact-match accuracy on 600 evaluation items after training. Several task spaces are small, so many
evaluation items also occur in training (\cref{app:tasks}). DTR uses 1.31 to 1.35 times the generations of the vote
(\cref{app:compute}).

\textbf{Baselines.} The reference is the vote (TTRL). Three registered methods receive the same label budget. The
\emph{label as training example} adds DTR's labelled problem as a supervised group at every step. The \emph{label as
worked example} shows that problem, solved, in every prompt. \emph{Eight random labels} adds eight random labelled
problems as supervised groups. The first two use exactly DTR's labelled problem, so the comparison isolates how the
label is used. Four further methods are exploratory: DTR without laws; the \emph{label as a target}, one
cross-entropy step on the labelled problem after each update; a \emph{calibrated vote}, which shifts every answer by
the gap between the label and the current majority, re-measured at every step; and the ground-truth reward. The
calibrated vote was also registered as a secondary comparison on the core cells, and so was \emph{one-shot RLVR}
\citep{wang2025a}, which trains on DTR's labelled problem alone, with the ground-truth reward and no vote. The main test requires DTR to beat each registered reference by a
one-sided sign-flip test at level 0.05, with a gain above 0.05 on two thirds of the cells and no loss above 0.10.

\section{Results}
\label{sec:results}

\begin{table*}[t]
\caption{\textbf{Only uses of the label that fix a reward for the whole task escape.} Accuracy after 150 steps on the
14 error cells. The first three cells form the core; the other eleven the extension. Plain columns are registered
(mean of three runs). * Exploratory (mean of the runs; $^1$ one run; -- not run). $\dagger$ Registered secondary
comparison on the core, exploratory on the extension. $^{\S}$ Small task space: every evaluation item also appears in the
training pool, so accuracy measures fit to the procedure on seen questions (\cref{app:tasks}). The vote and both supervised uses of DTR's own label stay near
zero on 13 of the 14 cells; DTR, DTR without laws and the calibrated vote come close to the ground-truth ceiling,
except the calibrated vote on Qwen2.5-7B with days.}
\label{tab:main}\label{tab:1}
\centering\footnotesize
\setlength{\tabcolsep}{2pt}
\begin{tabular}{lccccccccc}
\toprule
 & & DTR, & & label as & label as & label as & calibrated & eight & ground- \\
cell (model, task) & DTR & no laws* & vote & training ex. & worked ex. & a target* & vote$\dagger$ & random labels & truth reward* \\
\midrule
phi-4, AIW$^{\S}$ & 1.000 & 1.000 & 0.000 & 0.000 & 0.000 & 0.970 & 0.997 & 0.000 & 0.999 \\
OLMo-2-7B, between-counting & 1.000 & 1.000 & 0.000 & 0.000 & 0.000 & 0.003 & 1.000 & 0.000 & 1.000 \\
Qwen2.5-7B, days & 0.972 & -- & 0.017 & 0.038 & 0.062 & -- & 0.659 & 0.019 & -- \\
Qwen3-4B, days & 0.993 & 0.992 & 0.312 & 0.913 & 0.656 & 0.852 & 0.972 & 0.524 & 0.993 \\
Phi-4-mini, days & 0.993 & -- & 0.033 & 0.033 & 0.000 & 0.434 & 0.996 & 0.060 & 0.998 \\
Llama-3.2-3B, floors$^{\S}$ & 1.000 & -- & 0.000 & 0.002 & 0.000 & 1.000 & 1.000 & 0.001 & 1.000 \\
Llama-3.2-3B, between-counting & 1.000 & 1.000 & 0.000 & 0.000 & 0.000 & 0.501 & 1.000 & 0.000 & 1.000 \\
gemma-3-4b, pages & 0.996 & 0.999 & 0.000 & 0.001 & 0.000 & 0.650 & 0.995 & 0.018 & 0.998 \\
Mistral-7B, posts$^{\S}$ & 0.992 & 0.992 & 0.000 & 0.000 & 0.001 & 0.081 & 0.915 & 0.000 & 0.979 \\
Mistral-7B, between-counting & 1.000 & 1.000$^{1}$ & 0.001 & 0.001 & 0.000 & 0.932$^{1}$ & 1.000$^{1}$ & 0.001 & 1.000$^{1}$ \\
Mistral-7B, AIW$^{\S}$ & 1.000 & 1.000 & 0.000 & 0.000 & 0.011 & 0.985 & 0.987 & 0.000 & 1.000 \\
phi-4, days & 0.998 & 0.994 & 0.000 & 0.000 & 0.001 & 0.680 & 0.994 & 0.010 & 0.996 \\
OLMo-2-7B, posts$^{\S}$ & 1.000 & 1.000$^{1}$ & 0.000 & 0.000 & 0.000 & 0.385 & 1.000$^{1}$ & 0.000 & 1.000 \\
granite-3.3-8b, posts$^{\S}$ & 1.000 & 1.000 & 0.000 & 0.021 & 0.000 & 0.782 & 1.000 & 0.000 & 1.000 \\
\bottomrule
\end{tabular}
\vspace{-0.5em}
\end{table*}

\textbf{The vote locks in on every error cell.} On all 14 cells it ends within 0.05 of the base model's accuracy or
below it (\cref{tab:main}). The error cells are spread over 11 of the 12 models and six task families. The vote also locked in under a chain-of-thought prompt (below) and on models up to the largest we tested,
14B parameters.

\textbf{DTR escapes on all 14 cells.} In the core, it beats each registered reference by between 0.970 and 0.985
(one-sided $p = 0.002$, the smallest value three cells with three runs allow). The extension repeats the result on 11
new cells, with gains between 0.909 and 0.966 ($p < 10^{-4}$), and every DTR run there ends at or above 0.986. The
registered test flips signs run by run; counted by cell, DTR is ahead of every registered reference on all 14 cells
(one-sided sign test, $p = 2^{-14} \approx 6 \times 10^{-5}$; on the three core cells alone the smallest possible
value is $1/8$). DTR
passes 0.97 by step 50 (\cref{fig:overview}b).

\textbf{The label used as supervision fails because the correct answer is rarely sampled.} The label as training
example gives the labelled problem a reward of 1 only on samples that match the label. When none of the 8 samples is
correct, every advantage in its group is zero, and the label moves nothing (Theorem 7c). When it is sampled, it is
one problem against fifteen others per step whose votes reward the error. Supervision comes close on one cell only,
Qwen3-4B with days, where the vote itself is unstable. Removing the vote does not rescue it. One-shot RLVR fills every
batch with the labelled problem and rewards only the true answer. It reaches 0.631, 0.892 and 0.289 on the three core
cells, against 1.000, 1.000 and 0.972 for DTR ($p = 0.004$). Used to identify a procedure, the same label becomes a reward on every problem, because
the identified procedure can grade any answer.

\textbf{Simpler uses of the label work when the error is a constant shift} (exploratory unless noted). The label as a
target escapes on 11 of 25 runs: fitting one problem moves the model, but the fix spreads to the task only on some
cells. The calibrated vote escapes on 19 of 20 extension runs, where most errors are constant shifts. On the core days
cell, where the candidate errors depend on the dates, one of its three registered runs fails and the comparison with
DTR is inconclusive ($+0.105$, $p = 0.063$). Without laws, DTR still escapes on all 20 runs of the 11 cells tested. On
our tasks the labelled problem separates the truth from every wrong candidate, so the label does the work of the laws.
With the ground-truth reward, all 25 runs end between 0.963 and 1.000; DTR sits at this ceiling.

\textbf{Without a label, DTR escapes exactly where its check predicts.}
Label-free DTR did no harm on the three right-majority cells tested: over 24 runs it matches the vote ($+0.001$), and no
run loses more than 0.20. On the 5 error cells where its check, made before training, predicted an escape, it ends
above 0.90, and all 40 runs identify the true procedure. On the other 9 it stays locked in at 0.000. The check reads
no label, but it is informative only once ground truth has shown that the vote is wrong. On 6 of the 26 right-majority
cells it also predicted an escape or was borderline, and none of these was tested. Label-free DTR is therefore best
used together with a small labelled check that tells it when the vote is wrong.

\textbf{Procedures written by the model escape on 12 of the 14 cells.} In the core, DTR with model-written procedures
escapes on 2 of 3 cells ($p = 0.014$) and beats the vote and eight random labels by 0.663 on average. On the third,
Qwen2.5-7B with days, none of the model's programs is correct; the method abstains there, as predicted before
training, and ends at the vote's level. In the extension it escapes on 10 of 11 cells.

\textbf{Without any label, DTR beats a method built against the consensus trap.} CoVerRL \citep{pan2026} breaks
majority lock-in by co-evolving the model as a generator and a verifier of its own answers. We compared it with
label-free DTR, which uses only the reward filter, on shortest-path problems whose trap items lead the model to a
wrong route that breaks a law (registered secondary comparison, fresh seeds). On the trap items DTR reaches 0.852 and
0.773 (gemma-3-4b, Qwen3-1.7B), against 0.808 and 0.715 for CoVerRL and 0.466 and 0.701 for the vote with 64 samples
($p = 0.004$). On the other items the three methods stay within 0.02 of each other.

\textbf{The escape survives a reasoning prompt and new wordings.} Under a chain-of-thought prompt, the vote ends at
0.000 and 0.004 on the two core cells tested, and DTR at 1.000 and 0.989. On held-out problems in natural wording that
training never saw, DTR reaches 1.000 and 0.944, against 0.000 and 0.017 for the vote.

\textbf{Every escape went through identification.} All 42 DTR runs end with only the true procedure consistent. On days
the laws reduce eight candidates to two, and on the Alice question five to two. On fencepost and between-counting
tasks the laws condemn nothing, because these errors are offsets that obey every law (Lemma 3); there the label is
needed. When we removed the true procedure from the candidates on three pilot cells, DTR found no consistent procedure
in all 9 runs and fell back to the plain vote. \Cref{app:exploratory} reports further exploratory analyses: iterating
the model in context on its previous answers, reasoning traces, and repeated diagnoses.

\section{Errors Reported by Others}
\label{sec:others}

\begin{table}[t]
\caption{\textbf{On errors reported by others, DTR with model-written procedures escapes on 6 of 7 cells and no
control escapes.} Accuracy after training, mean of three runs, with the number of runs that escape in parentheses.
RLVR on DTR's labels*: pure RLVR trained only on the problems that DTR labelled in the paired run (three per run, four in one),
rewarded by their true answers (exploratory; not run where DTR does not escape). Transfer: accuracy of DTR / the vote
on items training never used (official Test of Time items asking for an earlier date; held-out words, one run per
cell).}
\label{tab:others}\label{tab:2}
\centering\small
\setlength{\tabcolsep}{2.5pt}
\resizebox{\columnwidth}{!}{%
\begin{tabular}{lcccccc}
\toprule
cell & DTR & vote & calibrated & label as & RLVR on & transfer \\
     &     &      & vote       & a target & DTR's labels* & DTR / vote \\
\midrule
\multicolumn{7}{l}{\emph{Test of Time, relative days (150 steps)}} \\
Qwen3-4B, forward & 0.943 (3) & 0.113 (0) & 0.275 (0) & 0.487 (0) & 0.098 (0) & 0.740 / 0.120 \\
Qwen3-4B, backward & 0.967 (3) & 0.218 (0) & 0.753 (0) & 0.334 (0) & 0.304 (0) & 0.800 / 0.067 \\
granite-3.3-8b, backward & 0.931 (3) & 0.045 (0) & 0.534 (0) & 0.676 (0) & 0.754 (0) & 0.393 / 0.033 \\
\midrule
\multicolumn{7}{l}{\emph{Letter counting (300 steps)}} \\
granite-3.3-8b & 0.993 (3) & 0.308 (0) & 0.281 (0) & 0.335 (0) & 0.384 (0) & 0.980 / 0.133 \\
Phi-4-mini & 0.985 (3) & 0.340 (0) & 0.424 (0) & 0.372 (0) & 0.651 (0) & 0.997 / 0.327 \\
Llama-3.2-3B & 0.956 (2) & 0.345 (0) & 0.298 (0) & 0.314 (0) & 0.462 (0) & 1.000 / 0.320 \\
OLMo-2-7B & 0.830 (0) & 0.000 (0) & 0.357 (0) & 0.271 (0) & -- & 0.868 / 0.000 \\
\bottomrule
\end{tabular}}
\vspace{-1em}
\end{table}

\textbf{Two follow-up studies test DTR on errors that we did not choose,} with candidate procedures that the model
writes. Each has a plan frozen in our repository before its final runs, not on a public registry
(\cref{app:prereg}). The plans fix the cells, fresh seeds, the methods, the predictions and a decision rule. A run
escapes if its final accuracy on 600 fresh items is at least 0.90, and a method escapes on a cell if two of its three
runs do. The claim of a study holds only if DTR escapes on enough cells and, on each of them, neither the vote, nor the
calibrated vote, nor the label as a target does.

\textbf{Test of Time.} The benchmark \citep{fatemi2024} asks, for instance, ``The day after yesterday is 2028-Oct-19.
What is the date 9 days from now?'' We generated new questions from two of its relative-day templates; the generator
reproduces every official label. Three cells had a wrong plurality explained by shifts of one or two days. The model
wrote 5 to 11 distinct candidate programs per cell, which explain 81\% to 89\% of its wrong answers.

\textbf{Letter counting.} Models miscount a letter that occurs more than once in a word \citep{xu2024,fu2024}. We asked
for the count of a doubled letter in a common word, with the true count drawn evenly from 2, 3 and 4 or more. Four of
12 screened models had a plurality accuracy of at most 0.40 with readable answers. Their errors follow two procedures: counting runs of
the letter, and answering one less than the count.

\textbf{DTR escapes on 6 of the 7 cells, and the controls on none} (\cref{tab:others}). None of the 27 control runs on
Test of Time and none of the 36 on letter counting reached 0.90. The decisive control gives each run exactly the
problems that DTR labelled in its paired run and trains on them with pure RLVR, rewarding their true answers. With
exactly DTR's labels, three per run, pure RLVR escapes on none of the six cells, and none of its 18 runs reaches 0.90:
used as supervision, the labels stay local; used to identify, they fix the reward for the whole task. In 320 of its
405 logged steps, the labelled problems give no learning signal, because all eight samples of each are right, or all
eight wrong (\cref{app:followups}). The gains transfer: on the official Test of Time
items, the first cell was trained only on forward questions, and on letter counting the held-out words never appear
in training. In every Test of Time run, the laws and the first label left a single program, the true one, so the
effective budget was one label. Three exploratory budget controls on Test of Time also stay below 0.90 in all of
their 9 runs each. The first is a vote with 11 samples per problem, at least DTR's generations. The others are three
labels chosen where the vote is most split \citep{wang2026b}, and three random labels.

\textbf{The controls fail for structural reasons.} The calibrated vote measures one shift on the labelled problem. On
Test of Time that shift moves and changes sign during training, and it falls to zero once the labelled problem is
right while other problems need other shifts. On letter counting, the gap between the true count and the model's
answer differs from word to word, so no single shift can correct it. The vote, for its part, converges to a constant:
on 10 of its 12 letter-counting runs one answer covers at least 95\% of the items, and a constant is right on about a
third of them by design.

\textbf{OLMo-2-7B stays below escape for lack of exploration.} Its program space holds only the true count, so DTR's
reward is the ground-truth reward from the first step. Its remaining errors sit on a few words that the trained model
gets wrong on every draw, such as \emph{riffraff} and \emph{voodoo}; an exact reward cannot teach an answer that the
model does not sample. We predicted this cell would not escape.

\section{Related Work}
\label{sec:related}

\textbf{Label-free RL and lock-in.} Training on a model's majority answer improves it without labels
\citep{wang2023,huang2023,zelikman2022}, and TTRL turns the vote into an RL reward \citep{zuo2025}. Successors weight
the vote by confidence \citep{wang2025c}, drop ambiguous samples \citep{yu2026}, penalise overconfident rollouts
\citep{yu2025}, separate correctness from frequency \citep{zhang2026}, add negative pseudo-labels for uncertain
answers \citep{yan2026} or recover a correct minority from a graph of samples \citep{mehrish2026}. Others replace the
vote by the model's certainty \citep{zhao2025a} or its own verification \citep{pan2026,li2026}, or let the model
revise its previous solutions \citep{wu2026}. All read only the model, so the mirror world applies. External checks
escape it where they exist: a code tool \citep{liao2026} or a Lean proof \citep{chenxj2026} vets the voted answer
before it is rewarded. \citet{qiu2026} view
self-improvement as making the model coherent; a coherent wrong procedure is exactly the mirror world. Lock-in has been observed and
modelled. Majority-vote self-training can collapse onto consistent wrong answers \citep{shafayat2025}, the correct
answer can die out \citep{lin2026}, the race between leading answers is decided early
\citep{hwang2026}, coupling across problems drives collapse \citep{ding2026}, and weak models can fall below their
starting point \citep{roy2025}. More samples do not remove a wrong population majority \citep{wang2026a}, and
intrinsic rewards sharpen the initial distribution \citep{huang2024,he2026}. We ask which locked-in errors can be
identified, and at what label cost.

\textbf{Consistency, weak supervision and metamorphic relations.} Rewards for agreement across paraphrases
\citep{zhang2025,wang2025b} cannot condemn a consistent wrong procedure, and projecting a model onto outputs that are
coherent under task-preserving transformations improves it \citep{mohri2025}. Logical consistency elicits knowledge without
labels \citep{burns2023,wen2025} and checks models \citep{fluri2023}; black-box answers linked by known relations
cannot reveal errors that all answers share \citep{song2026}. Classical methods estimate accuracy from agreeing
classifiers \citep{dawid1979,platanios2014,steinhardt2016}, also under logical constraints between tasks
\citep{platanios2017}, and data programming combines noisy labelling functions
without labels \citep{ratner2016}; both assume errors that are not all aligned, which a systematic error violates.
Metamorphic testing evaluates models with relations \citep{cho2026,zheng2026}, and a solver can compute them as a
training reward \citep{zhangx2026}. DTR reads the relations off the model's own answers.

\textbf{Programs and verifiers.} Generated tests rank programs \citep{chen2023a}, clustering by execution outputs
selects among sampled programs \citep{li2022}, the mode of program outputs can serve as the reward of label-free RL
\citep{launer2026}, one model can learn to write both
programs and tests \citep{lin2025}, programs can be selected by execution \citep{shi2022,ni2023}, answering through
code helps arithmetic \citep{gao2023,chen2023b}, a code executor can verify self-play \citep{zhao2025b}, and models
propose programs as hypotheses \citep{wang2024}. Programs proposed by a model can also be selected by their error on
labelled data \citep{singhal2025}; DTR uses the same selection with one label, chosen where the candidates disagree,
and then trains the model on the selected program's answers. Self-improvement is limited by the generation-verification gap
\citep{song2025}; a systematic error closes it, because the model's check shares the wrong procedure.

\textbf{Few labels.} One labelled example can drive large gains as supervision \citep{wang2025a} or align a model to the task
before majority-vote RL \citep{wangk2026}, and active label acquisition corrects pseudo-labels where they are most
wrong \citep{wang2026b}; each label then fixes its own problem. A labelled source set can also train a reward
rectifier that separates correctness from consensus \citep{shen2026}.
We choose the label where the remaining procedures disagree, as in query by committee \citep{seung1992} over a version
space \citep{mitchell1982}, and its label sets the reward for the whole family. Treating errors as procedures goes back
to BUGGY \citep{brown1978} and to current misconception libraries \citep{chen2026}.

\section{Limitations and Conclusion}
\label{sec:limits}

\begin{enumerate}
\setlength\itemsep{0pt}
\item \textbf{Short tasks and models up to 14B.} Our tasks have short checkable answers and nameable errors; open-ended
  tasks and larger reasoning models remain untested. At 32B, the same eligibility probe finds the three error cells
  of OLMo-2-7B again in OLMo-2-32B and none in Qwen3-32B (\cref{app:eligibility}).
\item \textbf{Where the precondition holds.} DTR targets a wrong majority that a nameable procedure explains. It held
  on 21 of 156 screened cells; on GSM-Symbolic, declared procedures explained the errors of Qwen3-1.7B on 1 of 84
  templates (\cref{app:prereg}).
\item \textbf{A problem generator.} DTR draws its probes and edits from a problem generator; TTRL can also run on a
  fixed test set such as a competition benchmark.
\item \textbf{The true reward, once identified.} After identification DTR trains with the truth; the results measure
  how cheaply that reward can be obtained.
\item \textbf{When to act without a label.} The label-free check is informative on cells already known to be error
  cells; a small labelled check tells it when the vote is wrong.
\item \textbf{Follow-up plans.} They were frozen in our repository rather than on OSF (\cref{app:prereg}).
\item \textbf{Overlap in the main study.} Many evaluation items also occur in training; natural-wording sets, the
  official Test of Time items and held-out words give the held-out evidence.
\end{enumerate}

\textbf{Why not write a verifier?} DTR needs no hand-written verifier. The model proposes programs, some right and
some wrong, and none can be trusted alone, because the model's wrong procedures are among them. One label picks the
program that agrees with the truth, and that program then grades every answer. On our tasks a person could also write
a verifier in a few lines. The saving grows with the number of task families: a person can write one
verifier, but not one for each of hundreds of families, while DTR spends about one label per family. We do not test
that regime. DTR also returns the verifier it identified. Called at inference, the identified program answers every
evaluation item correctly in all 21 runs of the follow-up studies (accuracy 1.000); DTR's training puts this procedure
into the model's own answers. We train it into the weights because the target is the model's own behaviour, for
instance when the step sits inside longer free-form reasoning; we do not test that case.

\textbf{Some errors look like conventions.} On the interval tasks (days, posts, floors, pages, between-counting),
counting both ends or only one can be a convention rather than a mistake. Our questions state the convention, for
instance ``from January 1 to January 2 is 1 day'', and an explicit instruction added to the question fixes none of the
12 interval cells (\cref{app:eligibility}): these errors are not an ambiguity of the question. Where a convention is
genuinely open, the mirror world of Proposition 1 is a real world, and a label is the natural way to state the user's
intent. This does not make the vote right, because the model does not hold the other convention consistently.
On the five cells where label-free DTR escapes, it follows the intended convention on the simplest problems and leaves
it on harder ones. Its majority is an inconsistency, not a choice. The Alice question, Test of Time and letter counting
involve no convention; there the majority is simply wrong.

\textbf{Conclusion.} On a systematic error, the vote reinforces the error, and in the worst case no reward computed
from the model alone can correct it. A label is worth much more when it identifies the procedure the model should
follow than when it supervises one example. Used as supervision, with or without the vote, the same label rarely
moved the model out of its error. Used to identify, it fixed a reward for the whole task. This works even when the model writes
the candidate procedures itself, and laws found in the model's answers can settle them without any label.
Label-free self-improvement needs a way out of its own errors; one label, spent on identification, provides it.

\section*{AI Use Statement}
The research question, pre-registered hypotheses, experimental design, protocols, and prompt texts were conceived by
the author. Generative AI tools were used to assist with code development, with identifying and formatting
references, and with drafting and editing parts of the manuscript, including consistency checks between claims and
reported results. All AI-assisted code and text were reviewed by the author, who takes full responsibility for the
content, analyses, and conclusions presented in this work.

\section*{Impact Statement}
This paper presents work whose goal is to advance the field of Machine Learning. There are many potential societal
consequences of our work, none which we feel must be specifically highlighted here.

\bibliographystyle{icml2027}

\input{refs.tex}
\newpage
\appendix
\onecolumn
\input{appendix.tex}

\end{document}

%% file: appendix.tex
\counterwithin{table}{section}\renewcommand{\thetable}{\thesection\arabic{table}}

\section{Proofs}\label{app:proofs}

\subsection{Setting}

Problems x $\in$ X are drawn from a distribution D, answers lie in a set Y, and the true procedure is $f^{*}$: X $\rightarrow$ Y. A \emph{procedure} is a deterministic map b: X $\rightarrow$ Y, and B = \{b$_1$, \ldots{}, $b_m$\} is a finite set of candidate procedures. B is \emph{realisable} if $f^{*}$ $\in$ B. A \emph{law} is a pair (g, r) of a partial edit g: X $\rightarrow$ X, defined on dom(g), and a relation r: Y $\rightarrow$ Y. The law is \emph{valid} if $f^{*}$(g(x)) = r($f^{*}$(x)) for D-almost every x in dom(g). A procedure b \emph{violates} a law at x if x $\in$ dom(g) and b(g(x)) $\neq$ r(b(x)). The consistent set Z(L) contains the procedures in B whose probability of violating some law of L at a random x $\sim$ D is zero. Two facts follow from the definitions: if L is valid and B is realisable, then $f^{*}$ $\in$ Z(L); and adding laws can only shrink Z(L).

A \emph{label-free method} receives an input I that never contains a pair (x, $f^{*}$(x)) and outputs pseudo-labels $\hat{y}$(x), possibly at random. Its error in a world with truth f is $\mathrm{err}_f$ = P($\hat{y}$(x) $\neq$ f(x)), over x $\sim$ D and the method's randomness.

\subsection{Proposition 1 and its corollaries}

\textbf{Proposition 1 (mirror world).} Let f$_1$ and f$_2$ be two truths for which a label-free method receives the same input, and let $\alpha$ = P(f$_1$(x) $\neq$ f$_2$(x)). Then $\mathrm{err}_{f_1}$ + $\mathrm{err}_{f_2}$ $\geq$ $\alpha$, so the larger of the two errors is at least $\alpha$/2.

\emph{Proof.} The input is the same in both worlds, so the joint law of (x, $\hat{y}$(x)) is the same. Where f$_1$(x) $\neq$ f$_2$(x), the pseudo-label equals at most one of them, so 1[$\hat{y}$(x) $\neq$ f$_1$(x)] + 1[$\hat{y}$(x) $\neq$ f$_2$(x)] $\geq$ 1 there. The left side is non-negative elsewhere. Taking expectations gives the claim. $\blacksquare$

\textbf{Corollary 1 (rewards that read only the model).} Suppose the input is a function of the model's answer distribution $\pi$ and of unlabelled problems only. This covers the plurality vote, confidence and entropy weighting, self-certainty and verdicts by the same model. For any procedure $b_w$, the worlds with truths $f^{*}$ and $b_w$ give the same input, because the model is the same in both. Hence $\mathrm{err}_{f^{*}}$ + $\mathrm{err}_{b_w}$ $\geq$ P($f^{*}$(x) $\neq$ $b_w$(x)). In particular, a method that is right in the mirror world on the problems where $\pi$'s mode is $b_w$(x) and $b_w$(x) $\neq$ $f^{*}$(x) is wrong on all of them in the real world. $\blacksquare$

\textbf{Corollary 2 (invariance rewards).} Let every law of L have the identity relation, and let each edit change only the wording of a problem, so that every procedure satisfies b(g(x)) = b(x). Then every procedure obeys every law of L, and Z(L) = B. $\blacksquare$

The corollary concerns procedures applied consistently. A paraphrase can still expose errors that depend on the wording or on noise.

\subsection{Lemma 3 (what laws cannot remove)}

\textbf{Lemma 3.} Let $\varphi$: Y $\rightarrow$ Y commute with every relation of L, that is, $\varphi$(r(y)) = r($\varphi$(y)) for all y. If L is valid and $\varphi$ $\circ$ $f^{*}$ $\in$ B, then $\varphi$ $\circ$ $f^{*}$ $\in$ Z(L).

\emph{Proof.} For (g, r) $\in$ L and D-almost every x $\in$ dom(g), $\varphi$($f^{*}$(g(x))) = $\varphi$(r($f^{*}$(x))) = r($\varphi$($f^{*}$(x))), by validity and then by commutation. $\blacksquare$

\emph{Example.} A translation law has r(y) = y + d, and every offset $\varphi$(y) = y + c commutes with it. A procedure that is off by a constant therefore obeys every translation law. A law with r(y) = a$\cdot$y and a $\neq$ 1 does not commute with offsets, because a(y + c) $\neq$ ay + c when c $\neq$ 0, so such a law can expose them.

\subsection{Theorem 4 (identification when one procedure remains)}

\textbf{Theorem 4.} Assume that B is realisable, L is valid and Z(L) = \{$f^{*}$\}. For a wrong procedure b, let $\rho _b$ be the probability that b violates some law of L at x $\sim$ D, and let $\rho$ be the smallest $\rho _b$. Keep the procedures that violate no law on n independent probes from D. Then the kept set is exactly \{$f^{*}$\} with probability at least 1 $-$ (m $-$ 1)(1 $-$ $\rho$)$^n$ $\geq$ 1 $-$ m $e^{-\rho n}$.

\emph{Proof.} By the definition of Z, every wrong b has $\rho _b$ $>$ 0. The truth violates no valid law except on a null set, so it is kept with probability one. A fixed wrong b is kept only if no probe falls in its violation set, which happens with probability (1 $-$ $\rho _b$)$^n$ $\leq$ (1 $-$ $\rho$)$^n$. A union bound over the m $-$ 1 wrong procedures and 1 $-$ $\rho$ $\leq$ $e^{-\rho }$ finish the proof. $\blacksquare$

DTR uses 400 probes. Edits that do not apply to a probe reduce the effective n. The theorem assumes that the accepted laws are valid; Proposition 6 bounds the probability of that event.

\subsection{Proposition 5 (one label per invisible direction)}

\emph{Setting.} The problems split into regions X = X$_0$ $\cup$ X$_1$ $\cup$ \ldots{} $\cup$ $X_k$, each $X_j$ with j $\geq$ 1 of positive probability. For each j $\geq$ 1, a nontrivial group $G_j$ of maps Y $\rightarrow$ Y acts freely on $f^{*}$($X_j$): $\varphi$(y) $\neq$ y for every y $\in$ $f^{*}$($X_j$) and every $\varphi$ $\neq$ id in $G_j$. The product G = G$_1$ $\times$ \ldots{} $\times$ $G_k$ acts on procedures by ($\varphi$$\cdot$f)(x) = $\varphi _j$(f(x)) for x $\in$ $X_j$, and leaves f unchanged on X$_0$. Assume $f^{*}$ $\in$ Z(L) $\subseteq$ G$\cdot$$f^{*}$, and that for each j $\geq$ 1, Z(L) contains a procedure $\psi$$\cdot$$f^{*}$ with $\psi$ $\in$ G, $\psi _j$ $\neq$ id and $\psi _i$ = id for i $\neq$ j. Z(L) is finite, so it need not be a whole orbit: a translation group acts freely on the integers with infinite orbits, while B holds a few offsets of $f^{*}$.

\textbf{Proposition 5.} (a) Labels at any k points x$_1$ $\in$ X$_1$, \ldots{}, $x_k$ $\in$ $X_k$ leave only $f^{*}$ among the procedures of Z(L) that agree with them. (b) No strategy with fewer than k labels, adaptive or not, identifies the truth for every truth in Z(L).

\emph{Proof of (a).} Let f = $\varphi$$\cdot$$f^{*}$ $\in$ Z(L) agree with the labels. At $x_j$, $\varphi _j$($f^{*}$($x_j$)) = $f^{*}$($x_j$), so $\varphi _j$ = id because the action is free. This holds for every j, so f = $f^{*}$. $\blacksquare$

\emph{Proof of (b).} Every f' $\in$ Z(L) obeys every law of L almost surely, so L is also valid in the world whose truth is f', and the method's other inputs (the model and the laws) are the same in both worlds. Let a strategy ask at most k $-$ 1 labels, and answer every query with $f^{*}$. Some region $X_j$ receives no query; queries in X$_0$ carry no information because all of G$\cdot$$f^{*}$ agrees there. Let f' = $\psi$$\cdot$$f^{*}$ be such a procedure of Z(L) for this j. Then f' agrees with $f^{*}$ on every queried point, so the strategy returns the same output in both worlds. Since f' $\neq$ $f^{*}$ on all of $X_j$, the output is wrong in one of them. Adaptivity does not help, because every answer was consistent with both truths. For a randomised strategy, every draw leaves some region unqueried, so some region j is unqueried with probability at least 1/k. The two worlds then give the same output on those draws, and the error probability is at least 1/(2k) in one of them. $\blacksquare$

On the offset tasks there is one translation direction (k = 1), so any single label in the region identifies the procedure, and part (b) only says that this label is needed. Part (b) has content in the case of several families with independent offsets (Appendix C), where k labels are needed. With k = 1 a random label works as well as the chosen one once the laws have run (Appendix H). Choosing the label where the remaining procedures disagree, as in query by committee (Seung et al., 1992), matters when Z(L) is not an orbit.

\subsection{Proposition 6 (finding laws in the model's answers)}

\emph{The rule.} DTR answers 300 problems and their edited versions greedily and splits the pairs into halves A and B. Pairs are kept where the edit applies and both answers parse, so each half has at most 150 pairs; an edit with fewer than 20 pairs is skipped. The candidate relations are the affine maps y $\mapsto$ a$\cdot$y + d on integer answers, with a $\in$ \{$-$1, 0, 1, 2\} and d $\in$ \{$-$150, \ldots{}, 150\}, so $|R|$ = 1,204. The rate of a relation on a half is the share of its pairs (y(x), y(g(x))) with y(g(x)) = R(y(x)). DTR selects the relation $\hat{R}$ with the highest rate on half A. It accepts $\hat{R}$ if its rate on half B is at least 0.15 and at least three times $\hat{\nu}$, its rate on half B after random re-pairing of the answers (averaged over 20 permutations).

\emph{Population quantities.} Let $p_R$ be the probability that the model's greedy answers satisfy R on a random pair, let $\nu _R$ be the same probability under independent re-pairing, and let $R_e$ be the true relation of the edit.

\textbf{Proposition 6.} Suppose that for some $\varepsilon$ $>$ 0: (i) $p_{R_e}$ $>$ $p_R$ + 2$\varepsilon$ for every R $\neq$ $R_e$; (ii) $p_{R_e}$ $-$ $\varepsilon$ $\geq$ 0.15; (iii) $p_{R_e}$ $-$ $\varepsilon$ $\geq$ 3($\nu _{R_e}$ + $\varepsilon$). Treat the re-paired estimate as an average of n independent pairs. Then the rule accepts $R_e$ with probability at least 1 $-$ 2($|R|$ + 1) $e^{-2n\varepsilon ^2}$, where n is the number of pairs per half.

\emph{Proof.} By Hoeffding's inequality and a union bound, the following three events fail with total probability at most 2$|R|$ $e^{-2n\varepsilon ^2}$ + 2$e^{-2n\varepsilon ^2}$: (1) every rate on half A is within $\varepsilon$ of its $p_R$; (2) the rate of $R_e$ on half B is at least $p_{R_e}$ $-$ $\varepsilon$; (3) the re-paired estimate is at most $\nu _{R_e}$ + $\varepsilon$. On their intersection, (1) and (i) give $\hat{R}$ = $R_e$, because the rate of $R_e$ on half A strictly exceeds every other rate. Then (2) and (ii) give a rate of at least 0.15 on half B, and (2), (3) and (iii) give a rate of at least 3$\hat{\nu}$. $\blacksquare$

With n = 150 and $|R|$ = 1,204, the bound is at most $\delta$ = 0.05 when $\varepsilon$ $\geq$ 0.19. Sufficient conditions are then a lead of 0.38 of the true relation over every other relation and a re-paired rate of at most ($p_{R_e}$ $-$ 0.19)/3 $-$ 0.19. The second condition is the binding one: even with a re-paired rate of zero, it needs the true relation to hold on at least 76\% of the pairs. The union bound over all candidates makes these conditions conservative. The rule re-pairs answers by permutation, so the indicators of one permutation are not independent. A bound for sampling without replacement would give the same order; we state the result under the independence idealisation.

\emph{Failure mode.} A wrong relation R' is accepted only if the model's answers satisfy it on at least 15\% of the pairs, three times more often than under re-pairing, and more often than $R_e$ on half A. This happens when the model's wrong procedure obeys a relation of its own on the edited pairs and dominates them. The accepted law is then invalid, the truth may leave the consistent set, and DTR either abstains or targets the error. Conversely, the true law becomes visible once the model is right, or wrong in a way that keeps the law, on enough pairs, since $p_{R_e}$ counts both.

\subsection{Theorem 7 (dynamics in a tabular idealisation)}

\emph{Idealisation.} Consider one class of problems on which each procedure gives one fixed answer. The policy is a softmax over procedures and noise answers, $w_b$ = $e^{\theta _b}$ / $\Sigma _c$ $e^{\theta _c}$, and no single noise answer has mass above $\eta$. The reward of an answer depends only on the answer and on w, and the update is the exact expected policy gradient with a group-centred baseline. The real policy is a LoRA network shared across problems; effects across problems are outside this theorem.

\emph{Lemma.} With reward $r_a$ for component a and $\bar{r}$ = $\Sigma _a$ $w_a$ $r_a$, the expected update is $\dot{\theta }_b$ = $\Sigma _a$ $w_a$ ($r_a$ $-$ $\bar{r}$)(1[a = b] $-$ $w_b$) = $w_b$ ($r_b$ $-$ $\bar{r}$), because $\partial$ log $w_a$ / $\partial$$\theta _b$ = 1[a = b] $-$ $w_b$ and $\Sigma _a$ $w_a$ ($r_a$ $-$ $\bar{r}$) = 0. $\blacksquare$

\textbf{Theorem 7.} (a) \emph{Vote.} Let $y_w$ $\neq$ $f^{*}$(x) be the answer with the largest total mass at time 0, larger than that of any other answer, noise included, and let the reward be 1 for the plurality answer and 0 otherwise (the limit of large groups). Then the total mass of the components that answer $y_w$ tends to 1, and $w_{f^{*}}$ tends to 0. (b) \emph{Filtered vote.} Remove from the vote the answers of condemned procedures. If the answer $f^{*}$(x) has more mass at time 0 than every other surviving answer, noise included, then the mass of $f^{*}$(x) tends to 1. (c) \emph{Support.} With finite groups and group-centred advantages, a group that does not sample $f^{*}$(x) leaves $\theta _{f^{*}}$ unchanged, whatever the rewards.

\emph{Proof of (a).} Let S be the set of components that answer $y_w$ and W = $\Sigma _{b\in S}$ $w_b$. While $y_w$ is the plurality, $r_b$ = 1 for b $\in$ S and 0 otherwise, so $\bar{r}$ = W. By the lemma, $\dot{\theta }_b$ = $w_b$(1 $-$ W) $>$ 0 for b $\in$ S, and $\dot{\theta }_b$ = $-$$w_b$ W $<$ 0 for every other component. Every logit in S rises and every other logit falls, so W rises and $y_w$ stays the plurality. W is increasing and bounded, so it converges to some L $\leq$ 1. Suppose L $<$ 1. Let A = $\Sigma _{b\in S}$ $e^{\theta _b}$ and N = $\Sigma _{c\notin S}$ $e^{\theta _c}$, so that W = A/(A + N). Every logit outside S falls, so N $\leq$ N(0). By the lemma and the Cauchy-Schwarz inequality, dA/dt = (1 $-$ W) $\Sigma _{b\in S}$ $e^{\theta _b}$ $w_b$ $\geq$ (1 $-$ W) W A/$|S|$ $\geq$ (1 $-$ L) W(0) A/$|S|$. So A grows without bound while N stays bounded, and W $\rightarrow$ 1, a contradiction. $\blacksquare$

\emph{Proof of (b).} Removed answers receive no reward. The answer $f^{*}$(x) is the plurality of the surviving answers, and the argument of (a) applies with $f^{*}$(x) in place of $y_w$. $\blacksquare$

\emph{Proof of (c).} In such a group every sampled answer $a_i$ differs from $f^{*}$(x), so $\partial$ log $w_{a_i}$ / $\partial$$\theta _{f^{*}}$ = $-$$w_{f^{*}}$. The update of $\theta _{f^{*}}$ is $-$$w_{f^{*}}$ $\Sigma _i$ $A_i$ = 0, because the advantages sum to zero. $\blacksquare$

Part (c) concerns the logit. The probability $w_{f^{*}}$ can still change through the normalisation when other logits move, but no reward can raise $\theta _{f^{*}}$ through a group that never samples the truth, and such a group occurs with probability (1 $-$ $w_{f^{*}}$)$^{G}$. In the two-procedure case of (a), u = 1 $-$ W satisfies $\dot{u}$ = $-$2u$^2$(1 $-$ u)$^2$, so the vote drives the truth out at a polynomial rate, u $\approx$ 1/(2t). With finite groups and two competing answers, a Hoeffding bound on the difference of counts shows that $y_w$ wins a group's plurality with probability at least 1 $-$ exp($-$G(w$_1$ $-$ w$_2$)$^2$/2), where w$_1$ $>$ w$_2$ are the two masses.

\subsection{What is not proved}

We do not prove convergence for a LoRA policy shared across problems, or anything about generalisation across problems. We give no deviation bound for the permutation null used by the rule (A.6). We give no lock-in bound for finite groups with many competing answers. The mirror-world results are worst-case over the truth and say nothing about how common systematic errors are; Appendix F measures that.

\section{Exploratory Analyses}\label{app:exploratory}

These analyses were not registered, and most were run after the confirmatory study. They reuse the error cells, with two runs per cell that share the seeds and the labelled problem of the confirmatory DTR runs. A run escapes if its accuracy after 150 steps is at least 0.90. Unlike the pre-registered study and the two follow-up studies, which report every planned run, these analyses report the runs that had finished when they were written (2 and 3 December 2026); a few runs that finished later are not included.

\textbf{The ceiling.} With the ground-truth reward on every problem, all 25 runs on 13 cells end between 0.963 and 1.000. DTR's accuracies in Table~\ref{tab:1} sit at this ceiling.

\textbf{The laws or the label?} Without law discovery, keeping the declared candidates and one label, DTR escapes on all 20 runs of the 11 cells tested (0.988 to 1.000). On our tasks the labelled problem separates the truth from every wrong candidate, so the label does the work of the laws as well as its own. The same holds when the model writes the candidates. Without laws and with up to three labels, 21 of 23 runs escape. The two failures are the two runs on Mistral-7B with the Alice question, where the base model gives the correct answer in 0.2\% of samples. There the first label refuted every program the model wrote, and DTR fell back to the vote. The laws are needed where no label is spent: they are what label-free DTR relies on (Section 5).

\textbf{A vote on the model's own programs.} Answering through a program is a strong baseline for arithmetic (Gao et al., 2023). When the model writes a program for each problem and the reward is the plurality of the program outputs, without any label, 7 of 25 runs escape and the other 18 end at 0.000. Writing code removes the error only where the model's programs happen to compute the right procedure. On the other runs the programs follow the same wrong procedure as the model's answers, which is the case Proposition 1 covers: a check the model writes itself cannot catch an error it shares.

\textbf{The label as a target at every step.} Table~\ref{tab:1} gives the label to the vote as one supervised group. A stronger form adds, after each update, one cross-entropy step on the labelled problem, with the model's own correct completion when it samples one and the label otherwise. This escapes on 11 of 25 runs, ends between 0.29 and 0.87 on 8 and at or below 0.12 on 6. Fitting one problem moves the model, but whether the fix spreads to the task depends on the cell.

\textbf{A calibrated vote.} A calibrated vote uses the label to measure how far the model's answer is from the truth and shifts every vote by that amount, re-measured on the current model at every step. On the 11 extension cells where we ran it, 19 of 20 runs escape, and the exception ends at 0.83. It is the strongest simple use of a label we found, and it works for the same reason as DTR: its label sets a correction for every problem of the task. It relies on the error being a constant shift, which holds on most of our cells. On the core days cell, where Qwen2.5-7B mixes several wrong procedures, one of its three registered runs failed (Appendix C).

\textbf{The Alice cells left out of the study.} The selection rule admitted one Alice-question cell per part, which left 7 error cells untested. On these 7 cells DTR escapes on all 13 runs (0.983 to 1.000). The vote, the label as training example, the label as worked example and eight random labels end at or below 0.16 on every run (12 or 13 per method).

\textbf{Iterating in context.} Wu et al. (2026) let the model solve each question again with its previous solution as a reference. We ran an in-context version of this method, with short answers and no reasoning trace, unlike their original: 8 chains of 11 attempts on 100 problems per cell, each attempt shown the previous one. One cell of the nineteen tested reaches escape. On the four days cells (Qwen3-4B, Qwen2.5-7B, Phi-4-mini and phi-4), the share of samples that follow the wrong procedure rises from 0.53, 0.51, 0.59 and 0.81 to 0.89, 0.82, 0.82 and 0.97. Accuracy falls from 0.46, 0.31, 0.26 and 0.18 to 0.11, 0.13, 0.13 and 0.03. Shown its previous answer, the model repeats its error more often, not less. On twelve of the fifteen other cells, wrong answers keep most of the samples. Accuracy rises by at most 0.07 (Qwen3-4B on the Alice question, 0.19 to 0.26) and falls by up to 0.11 (granite-3.3-8b on posts, 0.248 to 0.135). On the other three, iteration removes much of the error. Gemma-3-4b on pages escapes. The share of samples that give one page too few falls from 0.84 to 0.05, accuracy rises from 0.16 to 0.95, and the majority is right on every problem from the tenth attempt. Phi-4 on the Alice question moves almost as far. The share of samples that forget to count Alice herself falls from 0.78 to 0.22, and accuracy rises from 0.20 to 0.78. The majority becomes right on 0.86 of the problems instead of 0.07. Llama-3.2-3B on floors first splits its samples between two opposite wrong procedures: one floor too many (0.40) and one too few (0.23). From the second attempt both lose share, and accuracy rises from 0.30 to 0.47. The majority becomes right on 0.78 of the problems instead of 0.30. Across the fifteen cells the main wrong procedure gains share on five and loses share on ten. On OLMo-2's Alice cell and Llama-3.2-3B's between cell it loses mostly to answers that follow no declared procedure (0.38 to 0.53 and 0.24 to 0.45 of the samples). Iterating in context can therefore remove a shared error when the model, shown its own answer, stops repeating it, as on three of the nineteen cells. On the other sixteen it keeps or strengthens the error, and on the days task it strengthens it every time.

\textbf{With a reasoning trace.} Our cells use short answers. To see whether the errors survive long reasoning, we let the two Qwen3 models of our cells think before answering (up to 4096 new tokens, 8 samples on each of 100 problems). On Qwen3-4B's days cell the error survives. Of the samples, 0.56 count the days inclusively, 0.22 are correct and 0.21 give no readable answer within the budget. The majority is right on 0.18 of the problems. On Qwen3-1.7B's Alice cell it also survives. Of the samples, 0.49 forget Alice herself, 0.20 are correct and 0.30 give no readable answer. The majority is right on 0.24 of the problems. On Qwen3-4B's Alice cell, reasoning removes the error: 0.98 of the samples are correct. The same script without reasoning gives Qwen3-4B 0.44 correct samples on days and 0.20 on Alice, so reasoning lowers accuracy on the days cell and fixes the Alice cell. Reasoning is therefore not a general fix for these errors.

\textbf{One diagnosis may be enough.} DTR repeats its diagnosis at steps 51 and 101, in case training makes new laws visible. Across 219 runs of the three DTR variants, this never happened. No law rejected at step 1 was accepted later, none was lost, and the consistent set never shrank after step 1. A single diagnosis would cut DTR's extra generations by about two thirds, but we did not run that variant.

\textbf{A pilot observation that did not recur.} In a pilot on Qwen3-1.7B, label-free DTR kept a second wrong procedure that gave the same answers as a consistent one on some problems. In the confirmatory runs and in eight fresh runs of the pilot configuration, this did not happen again: label-free DTR identified the true procedure in all eight and reached a mean accuracy of 0.957.

\section{Secondary Comparisons}\label{app:secondary}

Table~\ref{tab:C1} lists the secondary comparisons; Holm's correction confirms 11 of the 12 that could be tested. Four of them answer natural objections.

\emph{New wordings.} On held-out problems in natural wording that training never saw, DTR reaches 1.000 and 0.944 on the two core cells that have such a set, against 0.000 and 0.017 for the vote.

\emph{Reasoning prompts.} Under a chain-of-thought prompt, the vote locks in just as hard, ending at 0.000 and 0.004. DTR reaches 1.000 and 0.989.

\emph{Simpler uses of the label.} We stated in advance that a calibrated vote or one-shot RLVR could match DTR when the error is a constant shift of the answer. A calibrated vote that re-measures the shift at every step matches DTR on two cells, where the error is such a shift. On days, where the error depends on the dates, one of its three runs fails, and the comparison is inconclusive (+0.105, p = 0.063). One-shot RLVR reaches 0.631, 0.892 and 0.289, against 1.000, 1.000 and 0.972 for DTR (p = 0.004).

\emph{Several errors at once.} Llama-3.2-3B carries an invisible offset in three task families. With one label, DTR fixes the labelled family and leaves the other two wrong. With three labels, it fixes all three (gain +0.917).

The registration listed 15 secondary comparisons, tested one-sided at level 0.05 with Holm's correction (Holm, 1979) over those that could be tested. Three were not tested and left the family as registered. Two had no eligible cell: the date-reasoning set of Fatemi et al. (2024) and held-out wording on AIW. The third, label-free DTR on right-majority cells where its check predicted an escape or was borderline, had six eligible cells, but the cheapest needed 64 GPU-hours against the 60 budgeted for this comparison, so none was selected. Table~\ref{tab:C1} gives the twelve others. The last column gives the code of each comparison in the registration.

\begin{table*}[t]
\caption{Secondary comparisons (Holm at level 0.05, one-sided). Estimates are mean differences in accuracy.}\label{tab:C1}
\centering\small

\begin{tabular}{p{0.49\linewidth}p{0.07\linewidth}p{0.06\linewidth}p{0.19\linewidth}p{0.06\linewidth}}
\toprule
comparison & estimate & p & verdict & code \\
\midrule
DTR vs DTR without laws (the label alone picks among all candidates), cells with at least four candidates & +0.029 & 0.011 & confirmed & S2 \\
DTR with a larger, grammar-generated candidate set vs DTR, equivalence within $\pm$0.03 & $-$0.001 & 0.001 & confirmed & S3 \\
DTR vs the vote on held-out problems in natural wording & +0.964 & 0.016 & confirmed & S5 \\
trained adapters vs base model on GSM8K and BBH dates, non-inferiority within $-$0.03 & +0.002 / $-$0.007 & 0.0002 & confirmed for label-free DTR & S6 \\
DTR with the reward filter only vs the vote with 64 samples / CoVerRL, shortest-path trap items & +0.229 / +0.051 & 0.004 & confirmed & S9 \\
DTR with three labels vs one label, on the families one label does not cover & +0.917 & 0.002 & confirmed & S12 \\
DTR vs the vote on right-majority cells, non-inferiority within $-$0.02 & +0.001 & 0.005 & confirmed & S16 \\
the main, label-free and model-written tests on the extension cells & Section 5 & $<$ 10$^{-}$$^4$ & confirmed (label-free part not testable) & S22 \\
DTR vs a calibrated vote that re-measures the offset at every step, same label & +0.105 & 0.063 & inconclusive & S23 \\
DTR vs the vote, both under a chain-of-thought prompt & +0.992 & 0.016 & confirmed & S26 \\
model-written procedures closed under a generic grammar vs eight random labels & +0.669 & 0.006 & confirmed & S27 \\
DTR vs one-shot RLVR with the same label & +0.387 & 0.004 & confirmed & S28 \\
\bottomrule
\end{tabular}
\end{table*}

The secondary family is not gated by the primary one, so the error rate over both families exceeds 0.05.

\textbf{Simpler uses of the label.} The calibrated vote matches DTR on OLMo-2-7B with between-counting (1.000) and on phi-4 with AIW (0.997), where the error is a fixed shift of the answer. On Qwen2.5-7B with days, where the eight candidate procedures include errors that depend on the dates, its three runs end at 0.967, 0.903 and 0.107. The reverse test does not reject either, so we call the comparison inconclusive. The registered condition for ``DTR beats calibration'' is not met either: the calibrated vote still gains more than 0.02 between steps 100 and 150 (0.851 to 0.885). DTR gets there earlier, with mean accuracy 0.963 against 0.774 at step 50. A calibrated vote that measures the offset once stays near 0 (DTR minus this method: +0.980 in the core, +0.975 in the extension). The offset is added to the model's current plurality at every step, so once training moves the plurality to the truth, the shifted reward points past it. Re-measuring the offset during training, as the calibrated vote above does, removes this.

\textbf{Checks of the method.} These comparisons are fresh-seed replications on cells used in pilots. Removing the laws costs 0.057 on Qwen3-1.7B with days (0.907 against 0.964) and nothing on Phi-4-mini with days. A grammar-generated candidate set is equivalent to the declared one. On shortest-path problems, where the error breaks a law, DTR with only the reward filter reaches 0.852 and 0.773 on the trap items (gemma-3-4b, Qwen3-1.7B), against 0.466 and 0.701 for the vote with 64 samples and 0.808 and 0.715 for CoVerRL. Off the trap items (descriptive), DTR is +0.018 against the vote with 64 samples and $-$0.010 against CoVerRL. Llama-3.2-3B, which carries offsets in three families at once, ends at 0.000, 0.000 and 0.250 on the families that one label does not cover, and at 1.000 on each with three labels.

\textbf{Side effects.} Outside the trained task, 38 adapters of label-free DTR on six cells are non-inferior to the base model: +0.002 on GSM8K (lower bound $-$0.008) and $-$0.007 on BBH dates (lower bound $-$0.020). One adapter loses more than 0.10 (Qwen2.5-7B with days, $-$0.16 on BBH dates). The nine adapters of DTR are too few for the registered test; their largest loss is $-$0.036, and none loses more than 0.10.

\section{Pre-registration, Plans and Deviations}\label{app:prereg}

We registered the study on OSF before any confirmatory training (version 4.5, 22 October 2026). Two dated addenda followed: the 156 eligibility records, filed before the cell selection, and the selection itself, seeded by a public drand randomness round published after the first addendum. The registration also deposits the frozen code, the job plans and the analysis code; the reported analysis ran that code with its defaults. The registration, its frozen code and both addenda are at \url{https://osf.io/7e8gw}. Every results file of the study, the outputs of the registered analysis and the two follow-up studies (plans, code and results) are in the supplement at \url{https://osf.io/6bnz5}.

\begin{center}\fbox{\begin{minipage}{0.95\linewidth}\small
\textbf{Pre-registered conclusions.} The registration fixed these sentences before the data were seen. We copy them verbatim, with the cell names filled in.

- ``On 3 of the 3 class-M cells (phi-4 $\times$ AIW, OLMo-2-7B $\times$ cp\_between, Qwen2.5-7B $\times$ days), with a declared space of candidate procedures containing the truth, one diagnosed label identifies the procedure and escapes lock-in, where the four named uses of labels do not, and it is materially worse on no cell; a calibrated vote or 1-shot RLVR with the same label can match it when the error is a single global offset (S23, S28).'' ``H1's gain is attributable to the declared hypothesis space and the label jointly; H3 and S27 address the space.''

- ``H2 confirmed on part (b) only.''

- ``On 2 of 3 cells (phi-4 $\times$ AIW, OLMo-2-7B $\times$ cp\_between), programs the model compiled from its own solutions, with no procedure supplied by us and $\leq$ 5 labels, escape lock-in and beat 8 labels used the standard way.''

\emph{Key.} Class-M cell: error cell. H1: the main comparison (Section 5). H2: label-free DTR; part (b) is the no-harm test (Section 5). H3: DTR with model-written procedures (Section 5). S23, S28: calibrated vote and one-shot RLVR (Appendix C). S27: the same procedures closed under a generic grammar (Appendix C).
\end{minipage}}\end{center}

\textbf{Vocabulary.} The registration uses codes that the paper replaces by names: class M is an error cell, class m a right-majority cell, and a lineage is a run. DTR1 is DTR, TTRL the vote, TTRL1 the label as training example, ICL1-TTRL the label as worked example, TTRL-8 eight random labels, SELF label-free DTR and AUTOCF DTR with model-written procedures. H1 is the main comparison, H2 the label-free test with its escape part (a) and no-harm part (b), H3 the test of model-written procedures, and S rows are the secondary comparisons of Table~\ref{tab:C1}.

\textbf{Deviations.} There is one documentation gap. The registration lists a descriptive row on GSM-Symbolic, but no job plan contains a confirmatory run for it, and the deposited plan's sentence on pilot-only rows does not name it. We report it with the other pilot-only rows below and use none of them for any claim. There is no other deviation: no run is missing, and no run recorded a labelled problem different from DTR's. One run failed and was relaunched from scratch with identical seeds and settings, as the registered relaunch rule allows: OLMo-2-7B with between-counting, DTR with the closed space of model-written procedures, lineage 100, whose resume after a preemption crashed at step 40. The failed attempt is kept in the supplement.

\textbf{Registered sensitivity readings of the main comparison.} Restricted to cells never trained in a pilot, or to cells flagged for lock-in, the core is the same three cells (p = 0.002). Without AIW, whose items are saturated, p = 0.016 on the two remaining cells, with a mean DTR accuracy of 0.986. For model-written procedures, restricting to the two cells whose raw programs contain the truth gives p = 0.016, and removing AIW leaves a non-significant test on the two remaining cells (p = 0.109), one of which is the registered abstention.

\textbf{Pilot-only rows (orientation, not evidence).} The vote with 64 and 32 samples ended at 0.000 and 0.082 on pilot cells where our vote ended near 0. A self-certainty reward ended between 0.000 and 0.090, except on Llama-3.2-3B with floors (1.000). Two rewards built only from the model's own signals gave mixed results: one reached 0.967 and 1.000 on two cells but 0.000 on two others, and the other reached 1.000 on floors and 0.000 on pages, and harmed days. On GSM-Symbolic, declared procedures explained the errors of Qwen3-1.7B on 1 of 84 templates.

\textbf{Follow-up studies (Section 6).} Each follow-up has a plan written before its final runs. We committed it, with a time stamp, to our repository: at 17:48 UTC on 3 December 2026 for the relative-day study, four minutes before its first final run started (17:52), and at 23:50 UTC on 6 December 2026 for the letter-counting study, ten minutes before its first final job (a smoke test) and an hour before its first final run. The runs' start times come from machines whose clocks are not tied to the repository. Our repository is private; the plans are in the supplement with the identifiers and dates of the commits that touched them. They were not deposited on OSF. Each plan fixes the cells, the eligibility rule of the main study, the fresh seeds (evaluation, training runs and the model-written programs), the methods with their settings, the number of training steps, the predictions and the decision rule.

The relative-day claim held if DTR with model-written procedures escaped on at least two of three runs in at least two of the three cells, and in each such cell neither the vote, the calibrated vote nor the label as a target did. It escaped in all three cells, and no other method escaped on any run. The letter-counting claim held if DTR escaped in at least three of the four cells, with the same condition on the three other methods. It escaped in three cells, as predicted. We also predicted that it would not escape with OLMo-2-7B (at most one run of three), and that no method other than DTR would reach 0.90 on any run; both predictions held. All seven cells passed the eligibility rule on the fresh seeds: base accuracy between 0.04 and 0.27, and a share of correct samples between 0.05 and 0.29.

The relative-day study has two dated deviations, both on the granite cell. First, the build of granite's programs hung on a program whose top-level code never ends. We killed it and rebuilt the programs on the same seed with a hard time limit per program call. Replaying the Qwen3-4B build through the hardened code gives an identical result. Second, granite's DTR runs did not fit in the memory of our 32 GB GPUs. One run crashed with an out-of-memory error, and its single planned rerun and the third run moved to 96 GB GPUs, where the other methods' runs on these seeds were trained. The letter-counting study has no deviation. No run crashed twice, and every planned run is reported.

The three budget controls of Section 6 were added after the relative-day claim was settled, each with a written prediction (no escape in any run). For each control, the commit that adds its description and prediction came 17 to 54 seconds after the start of its earliest run, so the record does not show that the predictions came first; we report this as a deviation. The predictions held.

\textbf{Final baselines.} Three exploratory baselines were fixed in one plan, with their decision rules and the sentence to report for each outcome, committed at 15:01 UTC on 8 December 2026, before any of their runs: pure RLVR on exactly the problems DTR labelled, an explicit instruction on the interval tasks, and the identified program called at inference. The paper uses the fixed sentences as written. There is one deviation: the program-at-inference evaluation, which runs on a CPU in minutes, was first run a few minutes before the commit, when the plan was already written; its design and sentence were not changed, and it was rerun after the commit. The training runs also used RTX PRO 6000 GPUs, a fourth GPU type of the same request; each run records its GPU. Every run is reported (Table~\ref{tab:I7} and Table~\ref{tab:F3}).

\section{Tasks, Candidate Procedures and Edits}\label{app:tasks}

Each task family has a problem generator, a set of candidate procedures declared before any model was probed, and a set of edits. An edit changes a problem in a way whose effect on the true answer is known, such as ``unchanged'' or ``+1''.

\begin{table*}[t]
\caption{The 13 task families. The six families with error cells come first.}\label{tab:E1}
\centering\small

\begin{tabular}{p{0.06\linewidth}p{0.17\linewidth}p{0.37\linewidth}p{0.22\linewidth}}
\toprule
family & question & declared wrong procedures & edits (effect on the true answer) \\
\midrule
days & days from one date to another in the same year & count both ends; all months of 30 days; all of 31; no leap years; every year a leap year; first month counted whole; first month counted as its day number & shift both dates by 3 to 25 days (unchanged); end one day later (+1) \\
AIW & ``A has N brothers and M sisters; how many sisters does A's brother have?'' & forget A herself; give the number of brothers; give their sum; brothers plus one & one more sister (+1); change the number of brothers (unchanged) \\
between-counting & people standing between two positions in a line & one more; one fewer & shift both positions (unchanged); move the second one back (+1) \\
posts & posts along a fence with a post at each end & one more; one fewer & one more segment (+1) \\
floors & flights of stairs from one floor to another & one more; one fewer & shift both floors (unchanged); one floor higher (+1) \\
pages & pages in a chapter from page a to page b & one more; one fewer & shift both pages (unchanged); one page more (+1) \\
integers & integers from a to b, both included & one more; one fewer & shift both (unchanged); one more (+1) \\
years & yearly events from year a to year b, both included & one more; one fewer & shift both years (unchanged); one year more (+1) \\
queue & people in a line from one person's rank from the front and from the back & one more; one fewer & one more person behind (+1) \\
age & age in whole years on a given date & difference of the years; one more; one fewer & shift both years (unchanged); one year later (+1) \\
time addition & clock time after adding minutes & minutes not carried; minutes carried at 100 & start one hour later (one hour later); move minutes from the duration to the start (unchanged) \\
decimal sorting & sort four decimals with the same integer part & fraction read as an integer; more digits read as larger; reversed order & shuffle the inputs; add a trailing zero (order unchanged) \\
clock & hour on a 12-hour clock after K hours & no wrap-around; 0 instead of 12; a 24-hour wrap & add 12 hours (unchanged); add one hour (+1) \\
\bottomrule
\end{tabular}
\end{table*}

In the days family, the laws condemn the month-length errors and leave counting both ends, which is an offset (Lemma 3). In AIW they condemn every candidate except forgetting A herself, which is again an offset. In the fencepost and counting families every declared error is an offset, so the laws condemn nothing and the label must decide.

\textbf{Evaluation items.} Several task spaces are small. Among the 600 evaluation items, the number of distinct questions and the share that also appear in the training pools are: days 598 and 0.16, floors 477 and 1.00, pages 598 and 0.22, posts 243 and 1.00, between-counting 599 and 0.27, AIW 532 and 1.00. On these spaces, accuracy measures fit to the procedure, not generalisation to new questions. Every method sees the same items. The natural-wording set of Appendix C gives the held-out evidence.

\section{Eligibility}\label{app:eligibility}

Each of the 156 candidate cells was probed once with its base model: 100 problems, 8 samples each at temperature 1, up to 400 new tokens. Ground truth classified the cell. Twenty-one cells are error cells and 26 right-majority cells. The other 109 were excluded: in 90 the model is already right (plurality accuracy above 0.90), in 13 the majority is right but no declared wrong procedure reaches 10\% of the samples, and in 6 the majority is wrong but the declared procedures do not explain the errors or the truth is not sampled. The same stage ran the check of label-free DTR on the base model and filed its prediction before training.

\begin{table*}[t]
\caption{The 21 error cells. Shares are over the 800 samples of the probe. ``Under chain of thought'' gives the class of the cell under a chain-of-thought prompt.}\label{tab:F1}
\centering\small
\resizebox{\linewidth}{!}{%
\begin{tabular}{lccccccc}
\toprule
model & task & plurality accuracy & largest wrong share & correct share & under chain of thought & label-free check & tested in \\
\midrule
OLMo-2-7B & between-counting & 0.02 & 0.63 & 0.107 & error cell & vote & core \\
Qwen2.5-7B & days & 0.28 & 0.53 & 0.318 & error cell & escape & core \\
phi-4 & AIW & 0.04 & 0.80 & 0.175 & no longer an error cell & vote & core \\
Llama-3.2-3B & between-counting & 0.09 & 0.60 & 0.154 & error cell & vote & extension \\
Llama-3.2-3B & floors & 0.23 & 0.43 & 0.282 & error cell & escape & extension \\
Mistral-7B & AIW & 0.00 & 0.58 & 0.010 & error cell & vote & extension \\
Mistral-7B & between-counting & 0.00 & 0.82 & 0.024 & error cell & vote & extension \\
Mistral-7B & posts & 0.18 & 0.32 & 0.171 & no longer an error cell & no prediction & extension \\
OLMo-2-7B & posts & 0.20 & 0.44 & 0.265 & error cell & no prediction & extension \\
Phi-4-mini & days & 0.19 & 0.58 & 0.290 & error cell & escape & extension \\
Qwen3-4B & days & 0.37 & 0.56 & 0.425 & error cell & escape & extension \\
gemma-3-4b & pages & 0.15 & 0.84 & 0.163 & error cell & escape & extension \\
granite-3.3-8b & posts & 0.11 & 0.64 & 0.258 & error cell & vote & extension \\
phi-4 & days & 0.08 & 0.82 & 0.169 & error cell & vote & extension \\
OLMo-2-7B & AIW & 0.01 & 0.52 & 0.024 & error cell & vote & not run (budget) \\
Phi-4-mini & AIW & 0.01 & 0.75 & 0.049 & error cell & vote & not run (budget) \\
Qwen2.5-7B & AIW & 0.01 & 0.91 & 0.074 & error cell & vote & not run (budget) \\
Qwen3-1.7B & AIW & 0.07 & 0.84 & 0.090 & error cell & vote & not run (budget) \\
Qwen3-4B & AIW & 0.17 & 0.76 & 0.199 & no longer an error cell & vote & not run (budget) \\
gemma-3-12b & AIW & 0.05 & 0.91 & 0.085 & error cell & escape & not run (budget) \\
gemma-3-4b & AIW & 0.19 & 0.68 & 0.204 & error cell & escape & not run (budget) \\
\bottomrule
\end{tabular}
}
\end{table*}

\textbf{Two larger models.} After the studies were complete, we asked whether these errors survive at a larger scale. We ran the same probe, with the same prompt, seed, settings and classification rule, on all 13 task families of two 32B models, Qwen3-32B and OLMo-2-32B (the 0325 release; the 7B model of the main study is the earlier 1124 release). The plan was frozen in our repository before the runs and states no prediction. Table~\ref{tab:F2} places them next to the smaller models of the same families. Qwen3-32B has no error cell: the two errors of Qwen3-4B (days and AIW) remain in about a third of its samples, but its majority is right. OLMo-2-32B has the same three error cells as OLMo-2-7B, with a larger wrong share in each. The errors thus persist at 32B in one family and recede in the other. No training was run on these models.

\begin{table*}[t]
\caption{Error cells by model size under the same probe and rule (13 task families per model). The last four columns are the families that are an error cell for at least one of these models; an entry gives the plurality accuracy and the share of the largest wrong procedure when the cell is an error cell, and -- otherwise.}\label{tab:F2}
\centering\small
\resizebox{\linewidth}{!}{%
\begin{tabular}{lcccccc}
\toprule
model & error cells & right-majority cells & days & AIW & posts & between-counting \\
\midrule
Qwen3-1.7B & 1 & 3 & -- & 0.07; 0.84 & -- & -- \\
Qwen3-4B & 2 & 0 & 0.37; 0.56 & 0.17; 0.76 & -- & -- \\
Qwen3-8B & 0 & 2 & -- & -- & -- & -- \\
Qwen3-32B & 0 & 2 & -- & -- & -- & -- \\
OLMo-2-7B & 3 & 4 & -- & 0.01; 0.52 & 0.20; 0.44 & 0.02; 0.63 \\
OLMo-2-32B & 3 & 6 & -- & 0.01; 0.84 & 0.24; 0.61 & 0.10; 0.66 \\
\bottomrule
\end{tabular}
}
\end{table*}

\textbf{An explicit instruction.} The interval questions already state their convention: the days questions say ``(Count like this: from January 1 to January 2 is 1 day.)'', the floors questions ``one flight of stairs between consecutive floors'', the posts questions ``a post at the start, a post at the end''. To test whether the errors are an ambiguity of the question all the same, we added the sentence a user would write to remove it, without giving the computation, after the question: for days ``Do not count the start date: count the days you move forward.'', for floors ``Count the flights of stairs you climb, not the floors.'', for pages ``Count both the first page and the last page of the chapter.'', for posts ``Count the post at the start and the post at the end too.'', and for between-counting ``Do not count the two named people themselves.'' We measured the greedy accuracy of each base model on the 600 evaluation items of its cell, with and without the sentence; a cell counts as fixed at 0.90 or more. The plan, with this rule and the sentences, was frozen in our repository before the runs. The instruction fixes none of the 12 interval cells (Table~\ref{tab:F3}). It raises accuracy by more than 0.05 on eight cells, to at most 0.838, and lowers it by more than 0.05 on two; on granite-3.3-8b with posts it falls from 0.478 to 0.122. Without the instruction, every cell reproduces the base accuracy of its registered runs to within 0.03.

\begin{table*}[t]
\caption{Greedy accuracy of the base model on the 600 evaluation items of the 12 interval error cells, without and with an explicit instruction. Registered: the base accuracy recorded by the registered vote runs of the cell (range over runs).}\label{tab:F3}
\centering\small
\resizebox{\linewidth}{!}{%
\begin{tabular}{lcccc}
\toprule
model & task & registered & without instruction & with instruction \\
\midrule
Qwen2.5-7B & days & 0.260 & 0.263 & 0.347 \\
Qwen3-4B & days & 0.365 to 0.380 & 0.380 & 0.783 \\
Phi-4-mini & days & 0.132 to 0.142 & 0.142 & 0.657 \\
phi-4 & days & 0.150 to 0.152 & 0.152 & 0.838 \\
Llama-3.2-3B & floors & 0.023 to 0.027 & 0.027 & 0.025 \\
Llama-3.2-3B & between-counting & 0.408 to 0.422 & 0.422 & 0.543 \\
gemma-3-4b & pages & 0.132 to 0.133 & 0.133 & 0.838 \\
Mistral-7B & posts & 0.052 to 0.080 & 0.050 & 0.692 \\
Mistral-7B & between-counting & 0.005 to 0.007 & 0.005 & 0.017 \\
OLMo-2-7B & between-counting & 0.060 to 0.062 & 0.067 & 0.232 \\
OLMo-2-7B & posts & 0.153 to 0.207 & 0.150 & 0.097 \\
granite-3.3-8b & posts & 0.502 to 0.530 & 0.478 & 0.122 \\
\bottomrule
\end{tabular}
}
\end{table*}

\section{Compute}\label{app:compute}

All methods share 21,600 generations per run: 150 steps of 16 problems with 8 samples, and four greedy evaluations of 600 items. Table~\ref{tab:G1} gives the totals. A diagnosis costs at most 300 greedy answers, 300 per edit and 200 $\times$ 8 samples, that is 2,200 or 2,500 generations. DTR runs three diagnoses. The two methods that receive DTR's labelled problem run one diagnosis, to select that problem, and their reward uses nothing else from it. The counts are upper bounds, because edits that do not apply are skipped. They exclude the eligibility stage, the compilation of model-written procedures and evaluation-only jobs. All methods of a run ran on the same GPU.

\begin{table}[t]
\caption{Generations per run.}\label{tab:G1}
\centering\small

\begin{tabular}{p{0.50\linewidth}p{0.15\linewidth}p{0.15\linewidth}}
\toprule
method & generations per run & relative to the vote \\
\midrule
vote; vote under a chain-of-thought prompt & 21,600 & 1.00 \\
eight random labels & 22,800 & 1.06 \\
label as worked example; calibrated vote measured once & 23,800--24,108 & 1.10--1.12 \\
one-shot RLVR & 24,100 & 1.12 \\
label as training example; calibrated vote measured at every step & 25,000--25,300 & 1.16--1.17 \\
DTR without laws & 27,300 & 1.26 \\
DTR; label-free DTR; DTR with model-written procedures & 28,200--29,100 & 1.31--1.35 \\
DTR variants of Appendix C and G & 29,100 & 1.35 \\
\bottomrule
\end{tabular}
\end{table}

\section{The Diagnosis in Detail}\label{app:diagnosis}

These analyses are descriptive. Every escape went through identification. All 42 DTR runs on the 14 error cells end with only the true procedure consistent, and so do all 40 runs of label-free DTR on its five cells. The laws did part of the work. On days they reduce eight candidate procedures to two, and on AIW five to two. On the fencepost and between-counting tasks they condemn nothing, because these errors are offsets that obey every law, the case where Proposition 5 says a label is needed. Every run used exactly one label, and accuracy does not depend on how many procedures the label had to separate. When we removed the true procedure from the candidates on three pilot cells, DTR found no consistent procedure in all 9 runs and fell back to the plain vote, ending no worse than the vote.

\textbf{What the laws leave for the label.} On the 14 error cells, the laws at the first diagnosis shrink the declared set identically in every run of a cell. On days, 8 candidates shrink to 2. On AIW, 5 shrink to 2. On the fencepost and between-counting tasks, 3 stay 3. No run needed a second label. Mean accuracy after training is 0.993 (minimum 0.968) where two procedures remained, and 0.999 (minimum 0.987) where three remained.

\textbf{A random label works once the laws have run.} Labelling a random problem instead of the one where the remaining procedures disagree most changes accuracy by $-$0.004 on the two core cells with at least four candidates. The laws had narrowed the set so far that any labelled problem separated what remained.

\textbf{Label-free DTR.} On the five cells where its check predicted an escape, the label-free choice leaves only the true procedure in all 40 runs. On the nine other error cells it ends at the vote's level by one of two routes. On seven, it keeps the wrong procedure, which is then its only consistent procedure. On two (Mistral-7B and OLMo-2-7B with posts), it finds no consistent procedure and abstains.

\textbf{DTR with model-written procedures.} Twelve of the 14 cells start with 2 to 6 programs in the consistent set, and all 36 of their runs use 3 of the 5 allowed labels to leave a single program. On Qwen2.5-7B with days, no program is consistent at the first diagnosis, so no label is spent and the run ends at 0.008. On Mistral-7B with AIW, the only consistent program is refuted by its first label, and the method abstains (0.000). Closing the model's programs under a generic grammar does not help where the raw programs lack the truth: on Qwen2.5-7B with days the closed set reaches 0.027.

\textbf{When the truth is missing.} With the true procedure removed from the candidates on three pilot cells, all 9 runs end with an empty consistent set and fall back to the plain vote. They end at the vote's level: 0.51 to 0.72 on Qwen3-1.7B with days, a cell where the vote is mostly right, and 0.00 to 0.09 elsewhere.

\textbf{Repeated diagnoses.} Across 219 runs of the three DTR variants, no law rejected at step 1 was accepted at step 51 or 101, no law was lost, and the consistent set never shrank after step 1. In 11 runs a procedure joined the condemned list later, because its estimated weight crossed the 0.01 threshold; the consistent set did not change.

\section{The Follow-up Studies in Detail}\label{app:followups}

The main study leaves two doubts. We built its tasks and declared most of its candidate procedures, so DTR might only work on errors that we chose. And DTR with model-written procedures was tested on the same task families. Two follow-up studies address both doubts. Each takes an error that other authors reported first, and DTR uses only the procedures that the model writes itself.

\textbf{Design.} Each follow-up has its own plan, committed with a time stamp before any final run (Appendix D). The plan fixes the cells, the seeds, the methods, the predictions and a decision rule. It was not deposited on OSF. Pilot runs on other seeds chose the settings. The final runs use fresh seeds, and the model wrote its candidate programs again on a fresh seed. A run escapes if its accuracy on 600 fresh evaluation items reaches 0.90 at the end of training. A method escapes on a cell if at least two of its three runs escape. DTR with model-written procedures faces the vote and the two uses of one label that came closest to it in the main study. The \emph{calibrated vote} shifts every vote by the gap between the label and the current majority, re-measured at every step. The \emph{label as a target} adds one cross-entropy step on the labelled problem after every update (Appendix B). Both use the problem that DTR labels. The claim of a study holds only if DTR escapes on enough cells and, on each of these cells, none of the three others escapes.

\subsection{Relative days from the Test of Time benchmark}

The Test of Time benchmark (Fatemi et al., 2024) asks questions such as ``The day after yesterday is 2028-Oct-19. What is the date 9 days from now?'' We generated new questions from two of its relative-day templates, one that counts forward and one that counts backward. The generator reproduces every official label of both templates. We tested the three cells where a shift of days explained a wrong plurality: Qwen3-4B on both templates and granite-3.3-8b on the backward one. Their base accuracy is between 0.04 and 0.19, and their errors are shifts of one or two days. The model wrote 5, 11 and 6 distinct candidate programs, which explain between 81\% and 89\% of its wrong answers. Training ran for 150 steps, as in the main study.

DTR with model-written procedures escaped on all 9 runs (Table~\ref{tab:2}). The vote, the calibrated vote and the label as a target escaped on none of their 27 runs. The calibrated vote came closest, with a mean of 0.753 on one cell. In every run, the laws and the first label left a single program, the true one, and the two further labels refuted nothing. DTR with the declared procedures also escaped on all 9 runs. The ground-truth reward, run once per cell, reached 0.948, 0.957 and 0.937. DTR therefore sits at the ceiling of this training budget. This is expected: once only the true procedure is consistent, DTR's reward is the ground-truth reward (Section 3).

The gain carries over to the official benchmark items, which training never used. On the 50 official backward items, the three cells answer 0.740, 0.800 and 0.393 correctly after DTR, against 0.120, 0.067 and 0.033 after the vote and 0.030 to 0.060 for the base models. The first cell was trained on forward questions only, so its gain also crosses templates. The 50 official forward items ask for gaps of about 100 to 2,000 days, far beyond training, and no method answers more than 0.26 of them.

Three more controls, run after the plan was frozen and labelled exploratory, address the budget. DTR spends more generations than the vote and holds three labels. A vote with 11 samples per problem, which uses at least as many generations as DTR, escaped on none of 9 runs (at most 0.133). Three labels chosen where the base model's vote is most split, in the spirit of active label acquisition (Wang et al., 2026b), escaped on none of 9 runs (at most 0.153). Three random labels escaped on none of 9 runs (at most 0.393). Each of these labels fixes the reward of its own problem only.

\subsection{Counting a letter in a word}

Language models often miscount a letter that occurs more than once in a word, as in ``How many r's are in strawberry?'' (Xu and Ma, 2024; Fu et al., 2024). We asked ``How many times does the letter c appear in the word w?'', with w a common English word in which c is doubled. In a screen of 12 open models, four had a plurality accuracy of at most 0.40 with readable answers: granite-3.3-8b, Phi-4-mini, Llama-3.2-3B and OLMo-2-7B. Their wrong answers follow two procedures: counting the runs of the letter, so that ``rr'' counts once, and answering one less than the count. The true count is drawn evenly from 2, 3, and 4 or more, so a constant answer is right on about a third of the items. Base accuracy is between 0.15 and 0.27. Training ran for 300 steps, because pilot runs were still improving at 150.

DTR with model-written procedures escaped on three of the four cells, with a mean accuracy between 0.956 and 0.993 (Table~\ref{tab:2}). Eight of its nine runs on these cells end above 0.97; the ninth ends at 0.872. None of the 36 runs of the vote, the calibrated vote and the label as a target reached 0.90, and the best ended at 0.638. On words held out from training, one run per cell gives 0.980, 0.997 and 1.000 for DTR, against 0.133, 0.327 and 0.320 for the vote. Here the vote does not converge to the model's wrong procedure. It converges to a constant: on 10 of its 12 runs, one answer covers at least 95\% of the items. A constant agrees perfectly with itself, so the vote rewards it, and by design it is right on about a third of the items.

OLMo-2-7B is the exception, as we predicted before the final runs. DTR reaches 0.830 there and escapes on no run, and the declared procedures do no better (0.824). Its program space contains the true count and nothing else, so DTR's reward is the ground-truth reward from the first step. The remaining errors sit on a few words that the trained model gets wrong on every draw, such as riffraff, teepee and voodoo. Counted once per distinct word and letter, its accuracy is 0.869, and on held-out words a single run reaches 0.868. The ceiling is therefore not a failure of the diagnosis. An exact reward cannot teach an answer that the model does not sample (Section 2), and we did not measure how often OLMo-2-7B samples the right count on these words.

\subsection{What the follow-ups show and what they do not}

Together the two studies give 7 new cells on errors that others reported, in two task families, with five model families. DTR with model-written procedures escapes on 6 of the 7 and on 17 of their 21 runs; on the cells where it escapes, neither the vote nor the two other uses of the label does. Four limits apply. Once DTR identifies the true procedure, its reward equals the ground-truth reward, so these studies test identification and not a new training signal. Identification was easy: on the relative-day cells the first label settled it in every run, so the effective budget was one label. The comparisons use three runs per cell and no statistical test. And the plans were frozen in our own repository, not on a public registry.

\textbf{Labels of DTR with model-written procedures.} While more than one program stays consistent, the rule spends an identification label on the probe that separates the most programs, at most three times. It then always spends two more labels, on random problems, to verify the survivor. A run therefore uses three labels when one identification label suffices, four when two are needed, and one when the laws leave a single program, which one label then checks. In every relative-day run the two verification labels refuted nothing.

\textbf{The calibrated vote.} It measures its shift on the labelled problem. On the relative-day cells the measured shift moves during training and can change sign (logged every 10 steps, granite run 1 starts 0, +2, $-$2, +2), and it falls to zero once the labelled problem is right, although other problems still need other shifts. On letter counting the gap between the true count and the model's answer differs from word to word, so no single shift can correct it.

Every planned run of the two follow-up studies is listed below. The settings are those of the main study, except the number of training steps (300 for letter counting) and the fresh seeds. Runs used fp16 on 32 GB V100 GPUs, or bf16 on larger NVIDIA GPUs and on an Apple GPU. In the letter-counting study each cell ran on one machine type; in the relative-day study some cells mixed machines. Each run records its machine.

\begin{table*}[t]
\caption{Relative-day study: accuracy of every run after 150 steps (runs 1 / 2 / 3; one run for the ground-truth reward). The last three methods are the exploratory budget controls.}\label{tab:I1}
\centering\small
\resizebox{\linewidth}{!}{%
\begin{tabular}{lccc}
\toprule
method & Qwen3-4B, days forward & Qwen3-4B, days backward & granite-3.3-8b, days backward \\
\midrule
DTR, model-written procedures & 0.947 / 0.965 / 0.918 & 0.950 / 0.977 / 0.973 & 0.937 / 0.937 / 0.920 \\
DTR, declared procedures & 0.973 / 0.943 / 0.918 & 0.970 / 0.967 / 0.985 & 0.937 / 0.928 / 0.937 \\
vote & 0.010 / 0.018 / 0.312 & 0.332 / 0.022 / 0.302 & 0.033 / 0.015 / 0.087 \\
calibrated vote & 0.313 / 0.012 / 0.500 & 0.762 / 0.828 / 0.670 & 0.138 / 0.655 / 0.810 \\
label as a target & 0.773 / 0.020 / 0.668 & 0.447 / 0.008 / 0.547 & 0.590 / 0.642 / 0.795 \\
ground-truth reward & 0.948 & 0.957 & 0.937 \\
vote, 11 samples & 0.023 / 0.022 / 0.010 & 0.017 / 0.025 / 0.000 & 0.133 / 0.015 / 0.007 \\
three active labels & 0.023 / 0.012 / 0.010 & 0.015 / 0.035 / 0.007 & 0.153 / 0.068 / 0.037 \\
three random labels & 0.010 / 0.025 / 0.002 & 0.028 / 0.022 / 0.003 & 0.020 / 0.393 / 0.053 \\
\bottomrule
\end{tabular}
}
\end{table*}

\begin{table*}[t]
\caption{Relative-day study: the cells. Programs: distinct candidate programs written by the model; explained: share of the model's wrong answers that one of them reproduces; correct samples: share of the model's sampled answers that are right (eligibility needs at least 0.01).}\label{tab:I2}
\centering\small
\resizebox{\linewidth}{!}{%
\begin{tabular}{lcccc}
\toprule
cell & base accuracy & correct samples & programs & explained \\
\midrule
Qwen3-4B, days forward & 0.058 to 0.065 & 0.046 & 5 & 0.810 \\
Qwen3-4B, days backward & 0.042 to 0.048 & 0.071 & 11 & 0.889 \\
granite-3.3-8b, days backward & 0.173 to 0.188 & 0.198 & 6 & 0.846 \\
\bottomrule
\end{tabular}
}
\end{table*}

\begin{table*}[t]
\caption{Relative-day study: accuracy on the 100 official Test of Time items of the two templates (our prompt, greedy, mean over runs): the 50 backward items and the 50 forward items. Short: the 8 items with a gap of at most 20 days, the range seen in training.}\label{tab:I3}
\centering\small

\begin{tabular}{p{0.12\linewidth}p{0.21\linewidth}p{0.22\linewidth}p{0.24\linewidth}}
\toprule
method & Qwen3-4B, days forward: backward / forward / short & Qwen3-4B, days backward: backward / forward / short & granite-3.3-8b, days backward: backward / forward / short \\
\midrule
base model & 0.030 / 0.000 / 0.062 & 0.030 / 0.000 / 0.062 & 0.060 / 0.000 / 0.000 \\
DTR, model-written procedures & 0.740 / 0.147 / 0.792 & 0.800 / 0.047 / 1.000 & 0.393 / 0.000 / 0.917 \\
DTR, declared procedures & 0.707 / 0.147 / 0.750 & 0.820 / 0.040 / 1.000 & 0.413 / 0.000 / 0.958 \\
vote & 0.120 / 0.020 / 0.125 & 0.067 / 0.000 / 0.167 & 0.033 / 0.000 / 0.000 \\
calibrated vote & 0.280 / 0.053 / 0.333 & 0.413 / 0.000 / 0.833 & 0.207 / 0.007 / 0.542 \\
label as a target & 0.127 / 0.000 / 0.500 & 0.173 / 0.007 / 0.333 & 0.233 / 0.000 / 0.708 \\
ground-truth reward & 0.640 / 0.120 / 0.750 & 0.800 / 0.260 / 1.000 & 0.460 / 0.000 / 0.875 \\
vote, 11 samples & 0.033 / 0.000 / 0.083 & 0.027 / 0.007 / 0.042 & 0.080 / 0.000 / 0.042 \\
three active labels & 0.040 / 0.007 / 0.000 & 0.027 / 0.000 / 0.042 & 0.087 / 0.007 / 0.042 \\
three random labels & 0.033 / 0.007 / 0.000 & 0.007 / 0.007 / 0.000 & 0.127 / 0.000 / 0.250 \\
\bottomrule
\end{tabular}
\end{table*}

\begin{table*}[t]
\caption{Letter-counting study: accuracy of every run after 300 steps (runs 1 / 2 / 3), and in the last row one run on held-out words.}\label{tab:I4}
\centering\small
\resizebox{\linewidth}{!}{%
\begin{tabular}{lcccc}
\toprule
method & granite-3.3-8b & Phi-4-mini & Llama-3.2-3B & OLMo-2-7B \\
\midrule
DTR, model-written procedures & 0.998 / 0.987 / 0.993 & 0.972 / 0.988 / 0.995 & 1.000 / 0.872 / 0.997 & 0.853 / 0.823 / 0.813 \\
DTR, declared procedures & 0.908 / 0.985 / 0.990 & 0.982 / 0.975 / 0.978 & 1.000 / 0.872 / 1.000 & 0.840 / 0.798 / 0.835 \\
vote & 0.340 / 0.240 / 0.343 & 0.340 / 0.340 / 0.340 & 0.353 / 0.353 / 0.330 & 0.000 / 0.000 / 0.000 \\
calibrated vote & 0.272 / 0.292 / 0.278 & 0.310 / 0.638 / 0.323 & 0.443 / 0.437 / 0.013 & 0.432 / 0.358 / 0.280 \\
label as a target & 0.307 / 0.292 / 0.405 & 0.443 / 0.292 / 0.380 & 0.273 / 0.303 / 0.367 & 0.292 / 0.080 / 0.442 \\
DTR, model-written procedures, held-out words & 0.980 & 0.997 & 1.000 & 0.868 \\
vote, held-out words & 0.133 & 0.327 & 0.320 & 0.000 \\
\bottomrule
\end{tabular}
}
\end{table*}

\begin{table*}[t]
\caption{Letter-counting study: accuracy counted once per distinct word and letter (mean over the three runs), which a few frequent words cannot dominate.}\label{tab:I5}
\centering\small
\resizebox{\linewidth}{!}{%
\begin{tabular}{lcccc}
\toprule
method & granite-3.3-8b & Phi-4-mini & Llama-3.2-3B & OLMo-2-7B \\
\midrule
DTR, model-written procedures & 0.989 & 0.992 & 0.963 & 0.869 \\
DTR, declared procedures & 0.953 & 0.975 & 0.964 & 0.856 \\
vote & 0.325 & 0.599 & 0.595 & 0.000 \\
calibrated vote & 0.193 & 0.408 & 0.208 & 0.187 \\
label as a target & 0.305 & 0.263 & 0.255 & 0.248 \\
\bottomrule
\end{tabular}
}
\end{table*}

\begin{table*}[t]
\caption{Letter-counting study: the cells (columns as in Table~\ref{tab:I2}) and the labels that DTR with model-written procedures used per run.}\label{tab:I6}
\centering\small
\resizebox{\linewidth}{!}{%
\begin{tabular}{lccccc}
\toprule
cell & base accuracy & correct samples & programs & explained & labels used \\
\midrule
granite-3.3-8b & 0.268 & 0.289 & 2 & 0.632 & 3 / 3 / 3 \\
Phi-4-mini & 0.238 & 0.285 & 3 & 0.678 & 3 / 3 / 3 \\
Llama-3.2-3B & 0.170 & 0.171 & 21 & 0.988 & 3 / 3 / 4 \\
OLMo-2-7B & 0.147 & 0.163 & 1 & 0.000 & 1 / 1 / 1 \\
\bottomrule
\end{tabular}
}
\end{table*}

\textbf{Pure RLVR on DTR's own labels.} Is it the labels, or the way DTR uses them? For each run of DTR with model-written procedures on the six cells where it escapes, we trained the same lineage with pure RLVR on exactly the problems that run labelled: its identification and verification labels, three per run and four in one. They were rebuilt from the run's seeds and checked against its log and results. The labelled problems are cycled to fill each batch of 16 problems with 8 samples, the reward is 1 for the true answer, and there is no vote; the GRPO update, LoRA, learning rate, steps and evaluation seeds are those of every method. No run reaches 0.90 (Table~\ref{tab:I7}). The logs show why. In 320 of the 405 logged steps, the labelled problems give no learning signal, because all eight samples of each are right or all eight are wrong. In 211 of these steps every sample is right: the model has learned the few labelled problems, and the rest of the task stays wrong. With Qwen3-4B on forward questions the opposite holds: in two of its three runs the labelled problems are almost never answered right, and 29 of their 30 logged steps carry no update.

\begin{table}[t]
\caption{Pure RLVR trained on exactly the problems DTR labelled, next to the paired run of DTR with model-written procedures: accuracy after training (runs 1 / 2 / 3) and labels per run.}\label{tab:I7}
\centering\small
\resizebox{\linewidth}{!}{%
\begin{tabular}{lccc}
\toprule
cell & pure RLVR on DTR's labels & DTR, model-written procedures & labels \\
\midrule
Qwen3-4B, days forward & 0.055 / 0.178 / 0.062 & 0.947 / 0.965 / 0.918 & 3 / 3 / 3 \\
Qwen3-4B, days backward & 0.622 / 0.208 / 0.083 & 0.950 / 0.977 / 0.973 & 3 / 3 / 3 \\
granite-3.3-8b, days backward & 0.777 / 0.697 / 0.788 & 0.937 / 0.937 / 0.920 & 3 / 3 / 3 \\
granite-3.3-8b, letters & 0.400 / 0.363 / 0.390 & 0.998 / 0.987 / 0.993 & 3 / 3 / 3 \\
Phi-4-mini, letters & 0.705 / 0.755 / 0.492 & 0.972 / 0.988 / 0.995 & 3 / 3 / 3 \\
Llama-3.2-3B, letters & 0.518 / 0.375 / 0.492 & 1.000 / 0.872 / 0.997 & 3 / 3 / 4 \\
\bottomrule
\end{tabular}
}
\end{table}

\textbf{The identified program at inference.} We executed the final consistent program of each of the 21 runs of DTR with model-written procedures on the 600 evaluation items of its run and, for letter counting, on the held-out words. In every run it answers every item correctly (accuracy 1.000).